\documentclass[journal]{IEEEtran}
\IEEEoverridecommandlockouts

\usepackage{cite}
\usepackage{amsmath,amssymb,amsfonts}
\usepackage{graphicx}
\usepackage{textcomp}
\usepackage{xcolor}
\usepackage{url}

\newtheorem{definition}{Definition}
\usepackage{algorithm}
\usepackage{algpseudocode}
\algrenewcommand{\algorithmicrequire}{\textbf{Input:}}
\algrenewcommand{\algorithmicensure}{\textbf{Output:}}

\usepackage{booktabs}
\usepackage{multirow}
\usepackage{array}
\usepackage{makecell}

\usepackage{caption}
\usepackage{subcaption}
\usepackage{tikz}
\usepackage{placeins}
\usetikzlibrary{positioning, calc, arrows.meta, shapes.geometric}

\usepackage{hyperref}
\hypersetup{colorlinks=true, linkcolor=blue, citecolor=blue, urlcolor=blue}

\usepackage{orcidlink}

\def\BibTeX{{\rm B\kern-.05em{\sc i\kern-.025em b}\kern-.08em
    T\kern-.1667em\lower.7ex\hbox{E}\kern-.125emX}}

\begin{document}

\title{LDP-GB-MST: A Granular Ball MST Clustering Algorithm for Large-Scale Datasets}

\author{Dongdong Cheng\,\orcidlink{0000-0003-3500-5461},~\IEEEmembership{Member,~IEEE,}
        Taotao Ran,
        Baoyu Yang,
        Jinlong Huang\,\orcidlink{0000-0003-1974-4328},
        Sulan Zhang\,\orcidlink{0000-0003-1092-375X},
        Shuyin Xia\,\orcidlink{0000-0001-5993-9563},~\IEEEmembership{Senior Member,~IEEE,}
        and Guoyin Wang\,\orcidlink{0000-0002-8521-5232},~\IEEEmembership{Senior Member,~IEEE}
\thanks{Dongdong Cheng is with the College of Big Data and Intelligent Engineering, Yangtze Normal University, Chongqing 408100, China. She is also with the Chongqing Key Laboratory of Computational Intelligence, Chongqing University of Posts and Telecommunications, Chongqing 400065, China. E-mail: cdd@yznu.edu.cn.}
\thanks{Taotao Ran and Shuyin Xia are with the Chongqing Key Laboratory of Computational Intelligence, the Key Laboratory of Big Data Intelligent Computing, and the Key Laboratory of Cyberspace Big Data Intelligent Security, Ministry of Education, Chongqing University of Posts and Telecommunications, Chongqing 400065, China. E-mail: rairman@163.com; xiasy@cqupt.edu.cn.}
\thanks{Baoyu Yang, Jinlong Huang and Sulan Zhang are with the College of Big Data and Intelligent Engineering, Yangtze Normal University, Chongqing 408100, China. E-mail: 739474028@qq.com, hjl@yznu.edu.cn; slzhang@yznu.edu.cn.}
\thanks{Guoyin Wang is with the Chongqing Key Laboratory of Brain-Inspired Cognitive Computing and Educational Rehabilitation for Children with Special Needs, Chongqing Normal University, Chongqing 401331, China. E-mail: wanggy@cqnu.edu.cn.}
\thanks{Corresponding authors: Shuyin Xia and Guoyin Wang.}%
}

\maketitle

\begin{abstract}
Graph-based clustering can incur high costs in nearest-neighbor construction and graph partitioning, while noisy samples may introduce spurious connections that distort cluster boundaries. We propose LDP-GB-MST, a clustering method based on a granular ball graph and a minimum spanning forest (MSF). The method first extracts local density representatives and the mapping from samples to representatives. It then generates granular balls from these representatives using neighborhood structure and local density, limiting the interference of noisy samples and anomalous boundary relations during ball formation. A sparse graph is constructed on the granular balls, with edge weights jointly determined by center distance, ball radius, and shared-neighborhood density. An MSF is partitioned under a minimum-cluster-size constraint, and the resulting labels are propagated to all original samples. Performing graph construction and partitioning on granular balls reduces the number of objects involved in these stages. We evaluated LDP-GB-MST against 12 representative clustering methods in 25 datasets. The method achieves competitive quality and efficiency by comparing state-of-the-art algorithms. Especially on two datasets with a scale of 100 million and complex distribution structures, our algorithm can achieve good clustering results in just ten minutes on a computer with a 16-core Intel Core i7-13700 CPU and 64~GB of RAM, maintaining high clustering accuracy while running 2-3 times faster by compared to algorithms that can obtain results on 100 million-scale datasets. The source code is available at \url{https://github.com/RAirMan/LDPGBMST}.
\end{abstract}


\section{Introduction}
\label{sec:intro}

Clustering partitions unlabeled data into internally coherent groups by analyzing the similarity relations among samples, and is a basic task in data analysis~\cite{macqueen1967kmeans,rodriguez2014dpc}. As data acquisition and storage capabilities grow, clustering is increasingly applied to datasets containing millions or even hundreds of millions of samples. In this setting, a clustering algorithm has to provide a reliable partition without paying an excessive computational cost in pairwise-relation computation and structural modeling~\cite{huang2020uspec,cheng2026fscplgb,peng2025sampling}. How to reduce the computational scale while retaining the information that supports the partition has therefore become a critical problem in large-scale clustering research.

Graph-based clustering methods represent samples as graph nodes and describe the data distribution through connections between nodes~\cite{shi2000ncut,vonluxburg2007spectraltutorial}. Compared with partitioning methods that only rely on cluster centers, a graph structure captures local connectivity in non-spherical data, making it more suitable for handling tasks involving clusters with complex shapes. Minimum spanning tree methods and their extensions form clusters by retaining the main connection paths in the graph and cutting edges that may separate different groups~\cite{zahn1971mst,cheng2021ldpmst,gagolewski2026lumbermark}. When graph nodes correspond directly to raw samples, however, nearest-neighbor construction, edge construction, and spanning-tree partitioning are all directly affected by the sample size. At the same time, noise points or local anomalous relationships can alter the distribution of connecting edges and affect the partition~\cite{lucinska2012knnspectral,yang2011densitysensitive}. Building the graph and running the spanning-tree clustering directly on large-scale data still have limitations~\cite{qiu2023fastldpmst}.

Using granular balls rather than individual samples as the basic computational unit reduces the number of objects from the sample size $N$ to the number of granular balls $M$. Existing large-scale spectral clustering methods often replace the entire sample set with a small number of representative or anchor points to construct a smaller similarity relation~\cite{huang2020uspec,nie2024fdbc}. Granular ball computing adopts a data representation made up of multiple samples. Each granular ball consists of a center, a radius, and the local data it covers, so that a group of nearby objects can participate in the downstream computation as a whole~\cite{xia2019granularball}. Many recent studies use granular balls as a data representation for large-scale clustering. For example, GBSC compresses the similarity matrix of spectral clustering through granular balls~\cite{xie2023gbsc}. FSC-PLGB uses pseudo-labels to guide granular ball partitioning and takes ball centers as anchors in large-scale spectral clustering~\cite{cheng2026fscplgb}. These methods show that granular balls can retain local distributional features while reducing the number of objects involved in computation, and provide a new data representation for relation modeling in large-scale clustering.

For large-scale clustering based on graph-partitioning, granular balls have to reduce the number of graph nodes and also preserve local structure that supports subsequent edge-cutting decisions. Existing granular ball generation methods usually start from raw samples or from initial granular balls formed on raw samples, and then organize the balls according to geometric quality criteria, nearest-neighbor relations, or pseudo purity~\cite{xia2024gbgeneration,cheng2024gbdbscan,cheng2026fscplgb}. When noisy samples or boundary outliers take part in ball formation directly, the resulting granular balls may mix different local structures, which in turn affects edge-weight computation on the granular ball graph. Once granular balls replace raw samples, a connection relation among granular balls that is suitable for a spanning forest partition still has to be designed, because relying only on the center distance between balls does not capture their relative geometric position or the association in local density. This calls for granular ball generation that limits direct interference from noise and boundary outliers, and for a sparse weighted graph over balls whose weights reflect the association in local density between balls.

This paper proposes LDP-GB-MST, a granular ball graph clustering method for large-scale data. The algorithm first extracts representatives by local density peaks search ~\cite{cheng2021ldpmst} and assigns the samples to the corresponding representatives and then generates granular balls on these representatives. Then it constructs a sparse granular ball graph based on shared neighborhoods between balls, with edge weights defined by the center distance, the radius, and the density of the shared neighborhood. On this granular ball graph the algorithm builds a minimum spanning forest (MSF), obtains granular ball clusters by cutting the high-weight candidate connections, and propagates the labels back to the raw samples.

The main contributions of this work are as follows.
\begin{itemize}
\item We propose a bottom-up granular ball generation method based on local density peaks. The method first obtains local density representatives and the assignment mapping from the original samples to the representatives through the local density peak search, and then builds granular balls step by step from these representatives, reducing the interference from noise and boundary anomalies.
\item We construct edge weights between granular balls by combining shared-neighborhood density, ball radius, and center distance. The construction jointly encodes the relative spatial position, the coverage and the shared-neighborhood information between granular balls, and supplies the edge weights for the minimum spanning forest partition.
\item We propose a granular ball-based MST clustering algorithm for large-scale data, namely LDP-GB-MST. The time complexity reduces to $O(N\log N)$ under the conditions in Section~\ref{subsec:complexity}. On 8 large-scale datasets of $10^6$--$10^7$ samples, the algorithm achieves the best or tied-best result on 14 out of 16 NMI/ARI entries, with a running time of $3$~s on million-scale and $16$--$35$~s on ten-million-scale data, up to $46\times$ faster than FAST-LDP-MST on ten-million-scale data. On CC\_100M and CG\_100M, it achieves the highest NMI and ARI, with average running times of 631.9~s and 628.1~s, respectively.
\end{itemize}

The rest of the paper is organized as follows. Section~\ref{sec:related} reviews related work on granular ball-based clustering, density peak clustering, and minimum spanning tree-based clustering. Section~\ref{sec:method} presents the details of LDP-GB-MST. Section~\ref{sec:exp} describes the experimental setup and analyzes the results, including the large-scale comparisons in Section~\ref{subsec:large_scale}. Section~\ref{sec:conclusion} concludes the paper.

\section{Related Work}
\label{sec:related}

Existing research related to LDP-GB-MST mainly covers granular ball-based clustering, density peak clustering for large-scale data, and clustering methods based on graphs and minimum spanning trees.

\subsection{Granular Ball-Based Clustering}
\label{subsec:rw_granularball}

Granular ball computing~\cite{xia2019granularball,pedrycz2024granular} describes the raw samples with a set of granular balls, each with a center and a radius, so that clustering can operate on granular balls rather than individual samples. This reduces the number of objects involved in the computation, while retaining local distributional information.

In clustering, granular balls have been incorporated into multiple clustering frameworks. For density-based clustering, GB-DBSCAN~\cite{cheng2024gbdbscan} generates granular balls from the nearest-neighbor relations of the raw samples and redefines density reachability between balls to reduce the number of objects that DBSCAN operates on directly. GB-DP~\cite{cheng2024gbdp} moves density computation and center identification to granular balls, reducing the cost of density peak clustering on large-scale data. GBK-DPC~\cite{ni2026gbkdpc} combines internal and external neighborhood densities to characterize the granular ball. AGB-DP~\cite{zhang2025adaptive} automatically selects cluster centers according to $\gamma=\rho\delta$ ranking. LGBQPC~\cite{jia2025lgbqpc} defines relative mass and geodesic distance on a granular ball $k$-nearest-neighbor graph. In addition, GBCT~\cite{xia2024gbct} builds clusters through a chain of nearest-similarity merges after ball splitting, and W-GBC~\cite{xie2024wgbc} places adaptive weights on granular ball similarities. On the spectral clustering and anchor-construction side, GBSC~\cite{xie2023gbsc} compresses the similarity matrix of spectral clustering via granular balls. FSC-PLGB~\cite{cheng2026fscplgb} first obtains pseudo labels via K-means, then recursively partitions granular balls by pseudo purity, and uses ball centers as anchors in large-scale spectral clustering. GB-FSE~\cite{liu2024granular} further uses granular ball centers for fast spectral embedding clustering. In addition to clustering, granular ball computing has been extended to multi-granularity nearest-neighbor modeling~\cite{xie2024mgnr}, streaming clustering~\cite{xie2024efficient}, anomaly detection~\cite{cheng2025gbmod,gao2025fuzzy}, and three-way decision~\cite{yang20243wc}.

From the perspective of ball generation, existing methods differ in the starting point of ball formation and in the partitioning criterion. One line of work starts by initializing all the raw samples as a granular ball and then dividing the ball iteratively according to the geometric quality criteria~\cite{xia2024gbgeneration,xie2024gbgpp} or pseudo purity~\cite{cheng2026fscplgb}. Another line generates granular balls directly from the nearest-neighbor relations of the raw samples~\cite{cheng2024gbdbscan}. The direction of the generation differs, but the input to ball generation is still the raw samples, their nearest-neighbor relations, or the initial granular ball formed on the raw samples. In this setting, the local members of a granular ball are sensitive to noise and boundary outliers.

Unlike the methods above, the generation of granular balls in LDP-GB-MST is built on local density peaks. The algorithm uses these local density peaks as the basic units for ball expansion. Because ball members consist of local density peaks, the process reduces the impact of noisy and boundary outliers on ball generation.

\subsection{Density Peak Clustering for Large-Scale Data}
\label{subsec:rw_dpc}

Density peak clustering (DPC), proposed by Rodriguez and Laio~\cite{rodriguez2014dpc}, measures the representativeness of a sample as a cluster center via its local density $\rho$ and its minimum distance $\delta$ to a sample with higher density. Samples with both high local density and large distance are chosen as cluster centers, and the remaining samples are assigned according to the density relation. The density peak identification in DPC does not depend on a spherical-cluster assumption and can identify non-convex clusters. However, the original DPC has to compute distances among a large number of samples, which produces high time and memory costs on large-scale data.

Existing work on scaling up DPC mainly focuses on aspects such as nearest-neighbor computation and block-based processing. KS-FDPC~\cite{li2023ksfdpc} computes local density from an improved mutual-nearest-neighbor relation and completes the partition through sub-cluster merging. FDPAN~\cite{ding2025fdpan} accelerates density peak clustering with approximate $k$-nearest neighbors and refines the center selection and sample assignment. BlockDPC~\cite{wang2026blockdpc} applies block and distributed computation to density peak identification on large-scale data. RDPCM~\cite{ding2025robust} introduces an optimized geodesic distance and a minimum spanning tree-based cluster number estimation index, and improves the applicability of DPC on manifold-structured data.

The way LDP-GB-MST uses local density information differs from these density peak clustering methods. Existing DPC methods and their extensions typically take density peak identification and density-based assignment as the core steps for the final clustering result. LDP-GB-MST instead generates granular balls from local density peaks. Local density peaks are the representatives of the data and the raw samples are assigned to their corresponding local density peaks according to the local density relations~\cite{cheng2021ldpmst}. These representatives are not used as the final clustering result; they are the input for the granular ball generation.

\subsection{Clustering based on Minimum Spanning Tree}
\label{subsec:rw_mst}

MST-based clustering represents data objects as graph nodes and uses weighted edges between nodes to describe local connections. Zahn~\cite{zahn1971mst} was among the first to use a minimum spanning tree (MST) for clustering, with the basic idea of forming multiple connected components by retaining low-weight connections and cutting edges of larger weight. Because the partition follows the local connection structure and does not require the clusters to have a specific geometric shape, MST-based methods are suited for data with complex distributions.

In MST clustering, the organization of graph nodes and the definition of edge weights directly affect the final partition. Cheng et al.\ proposed NaNLORE~\cite{cheng2017natural} and DLORE-DP~\cite{cheng2020dense} in succession, which build representative-based density peak clustering structures based on natural neighbors and dense cores. LDP-MST~\cite{cheng2021ldpmst} combines local density peak search with MST clustering, in which local density peaks serve as representatives for spanning-tree construction, and clusters are obtained by partitioning the tree. FAST-LDP-MST~\cite{qiu2023fastldpmst} further improves the efficiency of the corresponding steps of LDP-MST for large-scale data, improving the applicability of this line of methods to large-scale clustering tasks. In addition, HDBSCAN~\cite{campello2015hierarchical,mcinnes2017hdbscan} produces clusters at different granularities through hierarchical density estimation on the mutual-reachability minimum spanning tree. Building on this, the recent Lumbermark~\cite{gagolewski2026lumbermark} introduces a minimum cluster size lower bound to stabilize the splits, illustrating the role of size constraints in MST pruning.

LDP-GB-MST also uses a spanning forest for graph partitioning, but the nodes involved in the graph construction and forest partitioning are granular balls rather than raw samples or local density peaks. Since the sparse granular ball graph may contain multiple connected components, the algorithm builds the MSF on the granular ball graph and obtains the granular ball-level partition by cutting the high-weight candidate edges.

\section{The Proposed Method}
\label{sec:method}

\begin{figure}[!htbp]
  \centering
  \includegraphics[width=\columnwidth]{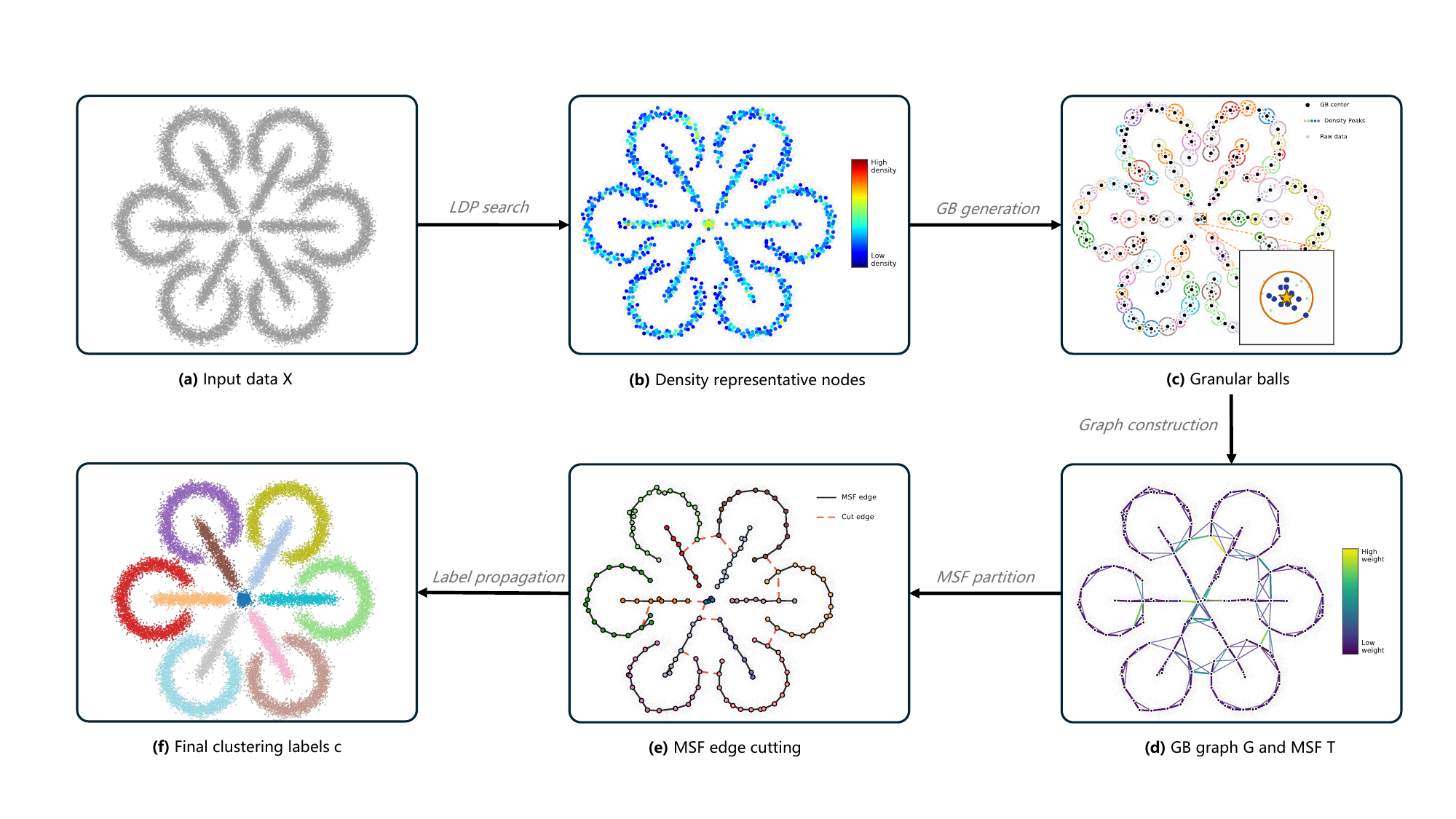}
  \caption{Overall framework of LDP-GB-MST. (a) Input data $\mathbf{X}$. (b) Density representatives $\mathbf{P}$ obtained by local density peak search. (c) Granular balls $\{B_j\}$ generated under density-peak guidance. (d) Weighted sparse granular ball graph $G$ and its minimum spanning forest $T$. (e) MSF edge cutting under the size threshold ratio. (f) Final cluster labels $\mathbf{y}$ after label propagation to original samples.}
  \label{fig:ldpgbmst-framework}
\end{figure}

Let $\mathbf{X}\in\mathbb{R}^{N\times d}$ denote the raw dataset, where $N$ is the number of samples and $d$ is the feature dimension; the final output is a sample-level cluster label vector $\mathbf{y}\in\mathbb{Z}^N$. Unlike granular ball methods that operate directly on raw samples, LDP-GB-MST first applies local density peak search~\cite{cheng2021ldpmst} to $\mathbf{X}$ to obtain a set of representatives together with an assignment mapping from raw samples to these representatives. The granular balls are then expanded on the representatives rather than on the raw samples, which reduces the influence of noise and boundary outliers on the generation of the granular balls; the subsequent graph construction and MSF partition are performed on the granular balls.

Given the set of granular balls, a sparse granular ball graph is built from the shared neighborhoods among the granular balls. The edge weight between the granular balls is jointly determined by their relative geometric distance and their shared neighbors' density. A minimum spanning forest is then constructed on the granular ball graph, and high-weight candidate edges are cut under a size threshold ratio to yield granular ball-level cluster labels, which are propagated back to the raw samples. The overall framework is illustrated in Fig.~\ref{fig:ldpgbmst-framework}.


\subsection{Granular Ball Generation on Local Density Peaks}
\label{subsec:gb_gen}

\begin{figure}[!htbp]
  \centering
  \includegraphics[width=\columnwidth,height=0.42\textheight,keepaspectratio]{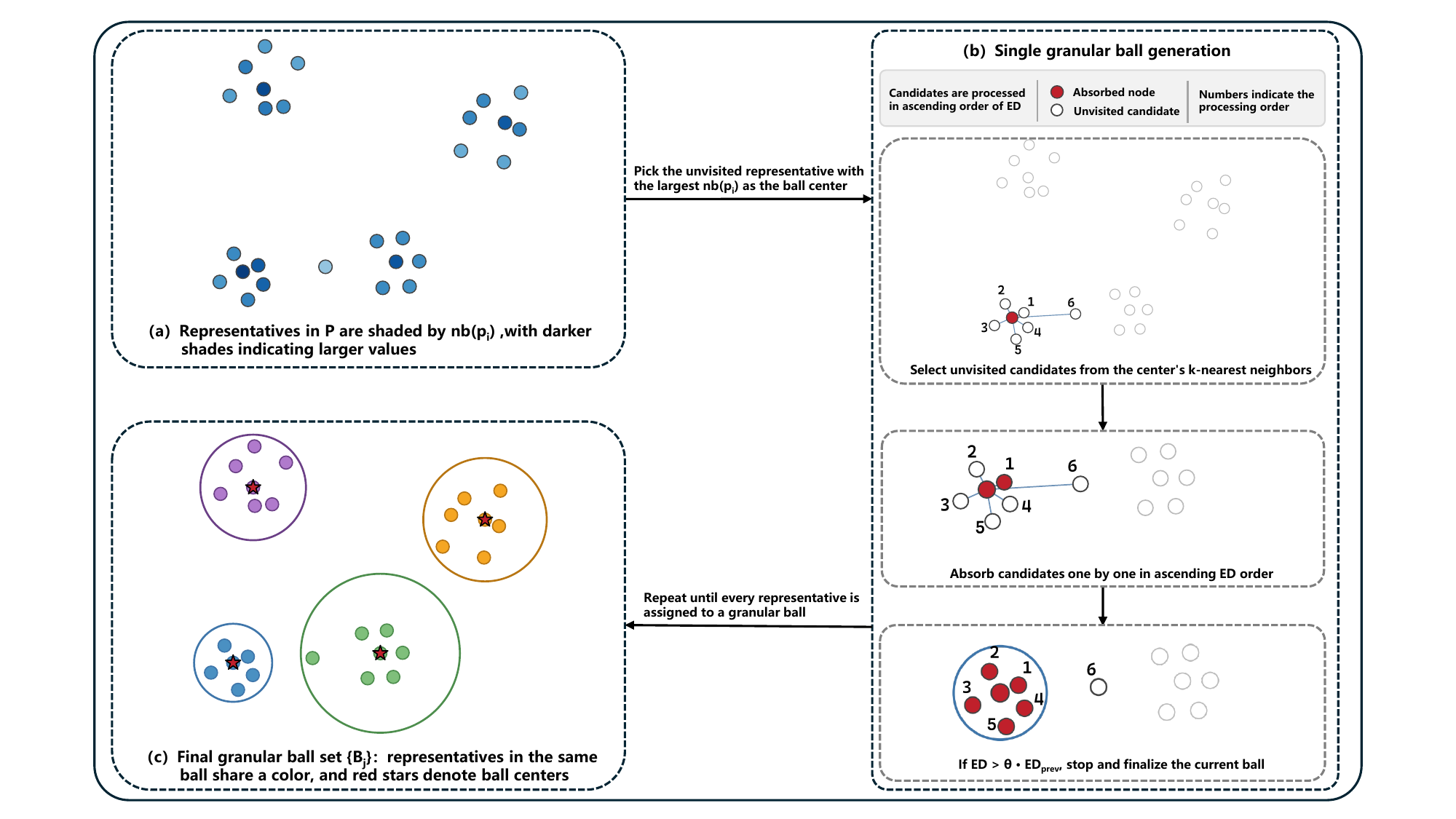}
  \caption{Granular ball generation guided by density peaks. (a) Representatives $\mathbf{P}$ shaded by $\mathit{nb}(p_i)$; darker points have larger reverse-$k$NN counts and are selected first as ball centers. (b) Single granular ball expansion from a chosen center: candidates from its $k$-nearest neighbors are absorbed in ascending order of $\mathrm{ED}(p_i, p_j)$ (numbers indicate the absorption order); the expansion terminates once $\mathrm{ED} > \theta \cdot \mathrm{ED}_{\mathrm{prev}}$. (c) The final granular ball set $\{B_j\}_{j=1}^{M}$: points in the same ball share a color, and red stars denote ball centers.}
  \label{fig:gb-process}
\end{figure}

We generate granular balls from the representatives $\mathbf{P}$ instead of the raw samples $\mathbf{X}$. Prior granular ball methods examine every $x_i \in \mathbf{X}$ and admit neighbors under a purity, radius, or nearest-neighbor criterion~\cite{xia2024gbgeneration,cheng2024gbdbscan,xie2024gbgpp}; noise and boundary points can seed small balls that are absorbed later. We replace this step with an expansion on $\mathbf{P}$ for two reasons. First, we expand balls on local density representatives to reduce the direct influence of noisy and boundary samples on ball formation. Second, seeds are ordered by reverse-neighbor count, with density used to break ties and to modulate the expansion distance through peak strength. Fig.~\ref{fig:gb-process} illustrates the whole procedure with three panels: (a) the seed order on $\mathbf{P}$, (b) the expansion of a single ball from a chosen seed, and (c) the resulting granular ball set.

For any sample $x_i \in \mathbf{X}$ and neighborhood scale $k$ (the LDP peak search hyperparameter inherited from~\cite{cheng2021ldpmst}), let $\mathrm{NN}_k(x_i)$ denote its $k$-nearest neighbor set and let $\mathit{nb}(x_i) = |\{x_t \in \mathbf{X} \mid x_i \in \mathrm{NN}_k(x_t)\}|$ denote the number of samples that select $x_i$ as one of their $k$-nearest neighbors. The local density combines these two quantities.

\begin{definition}[Local Density]
\label{def:density}
For a sample $x_i$, its local density is defined as the ratio of $\mathit{nb}(x_i)$ to the sum of distances to its $k$-nearest neighbors:
\end{definition}
\begin{equation}
\rho(x_i) = \frac{\mathit{nb}(x_i)}{\displaystyle\sum_{x_j \in \mathrm{NN}_k(x_i)} \lVert x_i - x_j \rVert_2}.
\label{eq:density}
\end{equation}
$\mathit{nb}(x_i)$ reflects the local topological centrality of $x_i$, while the sum of neighbor distances reflects the compactness of its neighborhood.

Based on the local density above, the local density peak search~\cite{cheng2021ldpmst} yields a set of representatives $\mathbf{P} = \{p_i\}_{i=1}^{|\mathbf{P}|} \subseteq \mathbf{X}$, the assignment mapping $\mathit{rep}: \{1, \ldots, N\} \to \{1, \ldots, |\mathbf{P}|\}$ from raw samples to representatives, and the density vector $\boldsymbol{\rho} = [\rho(p_1), \ldots, \rho(p_{|\mathbf{P}|})]^{\top}$. For all subsequent operations on $\mathbf{P}$, we set $k = \lceil \log_2 |\mathbf{P}| \rceil$. When $|\mathbf{P}| = 1$, the single representative directly forms one granular ball. The reverse KNN count $\mathit{nb}(\cdot)$ from Def.~\ref{def:density} is reused on $\mathbf{P}$: $\mathit{nb}(p_i) = |\{p_t \in \mathbf{P} \mid p_i \in \mathrm{NN}_k(p_t)\}|$.

The seed order directly affects the size and shape of the resulting balls. Sorting $\mathbf{P}$ by descending $\rho(p_i)$ is the obvious choice, but it fragments many local structures into single-element balls: the densest representative absorbs its equally dense neighbors, and the peripheral representatives are left with no unassigned neighbors of their own. We therefore sort $\mathbf{P}$ in descending order of $\mathit{nb}(p_i)$: a representative selected as a nearest neighbor by many others is a stable local center and absorbs its neighbors first when used as a seed. Fig.~\ref{fig:gb-process}(a) shades $\mathbf{P}$ by $\mathit{nb}(p_i)$: darker points are visited first as ball centers.

\begin{definition}[Peak Strength]
\label{def:S_pi}
For any representative $p_i \in \mathbf{P}$, its peak strength $S(p_i)$ is the fraction of its $k$ nearest neighbors whose density does not exceed that of $p_i$:
\end{definition}
\begin{equation}
S(p_i) = \frac{\bigl|\{p_t \in \mathrm{NN}_k(p_i) \mid \rho(p_t) \leq \rho(p_i)\}\bigr|}{k}.
\label{eq:S_pi}
\end{equation}
$S(p_i) \in [0, 1]$ approaches 1 when $p_i$ has larger density than most of its neighbors, marking $p_i$ as a strong local density peak.

\begin{definition}[Expansion Distance]
\label{def:ED}
Given a seed $p_i$ and a candidate $p_j \in \mathrm{NN}_k(p_i)$, the expansion distance $\mathrm{ED}(p_i, p_j)$ scales the Euclidean distance between $p_i$ and $p_j$ by a factor that grows with the peak strength of $p_j$:
\end{definition}
\begin{equation}
\mathrm{ED}(p_i, p_j) = \lVert p_i - p_j \rVert_2 \cdot \bigl(1 + \beta\, S(p_j)\bigr), \qquad \beta \geq 0.
\label{eq:ED}
\end{equation}
When $p_j$ carries a strong peak signature (large $S(p_j)$), its expansion distance is enlarged so that $p_j$ is examined later; the parameter $\beta$ controls the strength of this modulation.

Under plain Euclidean expansion, a representative sitting between two local density peaks is absorbed by whichever peak is visited first, merging the two local structures into one ball. Consequently, such a candidate may be visited later or excluded from $B_j$ and kept as a future seed.

Let $p_i$ be the current seed with initial ball $B_j = \{p_i\}$. We examine the unassigned representatives in $\mathrm{NN}_k(p_i)$ in ascending order of $\mathrm{ED}$. The first candidate is admitted into $B_j$ and its $\mathrm{ED}$ value is recorded as $\mathrm{ED}_{\mathrm{prev}}$. For every subsequent candidate we compare its $\mathrm{ED}$ value with $\theta \cdot \mathrm{ED}_{\mathrm{prev}}$: if the ratio exceeds $\theta$ we stop the expansion; otherwise the candidate is added to $B_j$ and $\mathrm{ED}_{\mathrm{prev}}$ is updated. An expansion example with six candidates is shown in Fig.~\ref{fig:gb-process}(b), where the numbers $1$--$6$ indicate the absorption order determined by $\mathrm{ED}$; candidates $1$--$5$ are admitted in turn, and candidate $6$ is rejected because its $\mathrm{ED}$ value exceeds $\theta \cdot \mathrm{ED}_{\mathrm{prev}}$ and triggers the stop condition.

\begin{definition}[Granular Ball]
\label{def:B_j}
Let $A(p_i) \subseteq \mathrm{NN}_k(p_i)$ denote the set of candidates admitted from seed $p_i$ under the expansion procedure (Alg.~\ref{alg:gb_gen}). The granular ball seeded at $p_i$ is the union of the seed and the admitted set:
\end{definition}
\begin{equation}
B_j = \{p_i\} \cup A(p_i).
\label{eq:ball_set}
\end{equation}
Its center and radius are:
\begin{equation}
c_j = \frac{1}{|B_j|} \sum_{p \in B_j} p, \qquad r_j = \max_{p \in B_j} \lVert p - c_j \rVert_2.
\label{eq:center_radius}
\end{equation}
We traverse $\mathbf{P}$ in this seed order and obtain the granular ball set $\{B_j\}_{j=1}^{M}$ together with the mapping $\mathit{gb}(p)$ that returns the index of the ball containing $p$; Fig.~\ref{fig:gb-process}(c) shows the final granular ball set on the same example, with representatives in the same ball sharing a color and red stars marking the ball centers. The mappings $\mathit{rep}(i)$ and $\mathit{gb}(p)$ are used in Section~\ref{subsec:mst} to recover the sample-level labels. Algorithm~\ref{alg:gb_gen} summarizes the procedure.

\begin{algorithm}[!t]
\caption{Granular Ball Generation}
\label{alg:gb_gen}
\begin{algorithmic}[1]
\Require Dataset $\mathbf{X} \in \mathbb{R}^{N \times d}$, neighbor count $k$, parameters $\beta \geq 0$, $\theta > 1$
\Ensure Representatives $\mathbf{P}$, granular balls $\{B_j\}_{j=1}^{M}$, mappings $\mathit{rep}(\cdot), \mathit{gb}(\cdot)$
\State Compute $\mathrm{NN}_k(x_i)$ on $\mathbf{X}$; obtain $\mathit{nb}(x_i)$ and density $\rho(x_i)$ by Eq.~(\ref{eq:density})
\State Extract representatives $\mathbf{P}$ via local density peak search; record $\mathit{rep}(i)$ for each $x_i \in \mathbf{X}$
\If{$|\mathbf{P}| = 1$}
    \State $B_1 \gets \{p_1\}$; $c_1 \gets p_1$; $r_1 \gets 0$; $\mathit{gb}(p_1) \gets 1$; $M \gets 1$; \Return
\EndIf
\State Set $k \gets \lceil \log_2 |\mathbf{P}| \rceil$; compute $\mathrm{NN}_k(p_i)$ on $\mathbf{P}$
\State Reuse $\rho(p_i)$ from the LDP search; compute $\mathit{nb}(p_i)$ on $\mathbf{P}$; compute $S(p_i)$ by Eq.~(\ref{eq:S_pi})
\State Sort $\mathbf{P}$ in descending order of $\mathit{nb}(p_i)$, ties broken by descending $\rho(p_i)$; mark all $p_i$ as unassigned
\State $j \gets 1$
\For{each unassigned $p_i \in \mathbf{P}$ in sorted order}
    \State Initialize $B_j \gets \{p_i\}$; mark $p_i$ assigned
    \State Collect unassigned $p_j \in \mathrm{NN}_k(p_i)$ and sort them in ascending order of $\mathrm{ED}(p_i, p_j)$
    \If{the sorted list is non-empty}
        \State Let $p_{\mathrm{first}}$ be the first element; admit $p_{\mathrm{first}}$ into $B_j$; mark assigned; $\mathrm{ED}_{\mathrm{prev}} \gets \mathrm{ED}(p_i, p_{\mathrm{first}})$
        \For{each subsequent $p_j$ in the sorted list}
            \If{$\mathrm{ED}(p_i, p_j) > \theta \cdot \mathrm{ED}_{\mathrm{prev}}$}
                \State \textbf{break} \Comment{expansion terminates}
            \EndIf
            \State Admit $p_j$ into $B_j$; mark assigned; $\mathrm{ED}_{\mathrm{prev}} \gets \mathrm{ED}(p_i, p_j)$
        \EndFor
    \EndIf
    \State Compute center $c_j$ and radius $r_j$ from $B_j$ by Eq.~(\ref{eq:center_radius})
    \State Set $\mathit{gb}(p) \gets j$ for every $p \in B_j$; $j \gets j + 1$
\EndFor
\State $M \gets j - 1$; \Return $\mathbf{P}, \{B_j\}_{j=1}^{M}, \mathit{rep}(\cdot), \mathit{gb}(\cdot)$
\end{algorithmic}
\end{algorithm}

\subsection{Granular Ball Graph Construction}
\label{subsec:graph}

Given the granular ball set $\{B_j\}_{j=1}^{M}$ produced in Section~\ref{subsec:gb_gen}, we construct a sparse weighted graph $G=(V,E,W)$ with $V=\{B_j\}_{j=1}^{M}$ on which the subsequent MSF partition operates. Rather than enumerating all $\binom{M}{2}$ ball pairs, we admit an edge only when two balls are witnessed by a common local neighborhood of some representative. This subsection reuses the KNN result on $\mathbf{P}$ and the scale $k=\lceil\log_2|\mathbf{P}|\rceil$ from Section~\ref{subsec:gb_gen}.

\begin{definition}[Local Neighborhood Ball Set]
\label{def:L_pi}
For a representative $p_i \in \mathbf{P}$, applying the mapping $\mathit{gb}(\cdot)$ to $p_i$ and to every point in $\mathrm{NN}_k(p_i)$ collects the granular balls that occur in the local neighborhood of $p_i$.
\end{definition}
\begin{equation}
L(p_i) = \{\mathit{gb}(p_i)\} \,\cup\, \{\, \mathit{gb}(p_t) \mid p_t \in \mathrm{NN}_k(p_i) \,\}.
\label{eq:local_ball_set}
\end{equation}
$L(p_i)$ collects the granular balls that lie near $p_i$; any pair inside $L(p_i)$ is a candidate for a graph edge.

Two distinct granular balls $B_u$ and $B_v$ that both appear in some $L(p_i)$ share a common witness; the representatives inside their shared neighborhood connect the two balls, and their accumulated density measures the strength of the connection.

\begin{definition}[Shared Neighborhood]
\label{def:Omega_uv}
For distinct ball indices $u \neq v$, the shared neighborhood $\Omega(u,v)$ collects the representatives whose local ball set contains both indices $u$ and $v$:
\end{definition}
\begin{equation}
\Omega(u,v) = \{\, p_i \in \mathbf{P} \mid u \in L(p_i),\; v \in L(p_i) \,\}.
\label{eq:Omega_uv}
\end{equation}

\begin{definition}[Shared-Neighborhood Density]
\label{def:rho_uv}
For a pair with $\Omega(u,v)\neq\emptyset$, the shared-neighborhood density $\rho(u,v)$ aggregates the local densities of the witness representatives:
\end{definition}
\begin{equation}
\rho(u,v) = \sum_{p_i \in \Omega(u,v)} \rho(p_i).
\label{eq:rho_uv}
\end{equation}
An edge is admitted into $G$ only for pairs with a non-empty shared neighborhood:
\begin{equation}
E = \{\,(u,v) \mid u < v,\ \Omega(u,v) \neq \emptyset\,\}.
\label{eq:edge_set}
\end{equation}
A larger $\rho(u,v)$ indicates that many high-density witnesses lie between $B_u$ and $B_v$, which the edge weight below turns into a smaller connection cost.

\begin{figure}[!htbp]
  \centering
  \includegraphics[width=0.85\columnwidth]{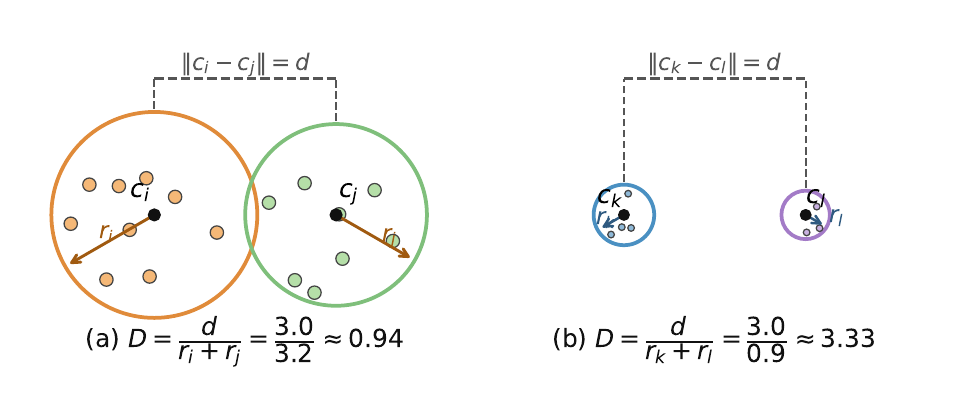}
  \caption{Two ball pairs sharing the same center distance $\lVert c_u-c_v\rVert_2$. (a) Large-scale pair with $D(u,v)<1$: overlap. (b) Small-scale pair with $D(u,v)>1$: separation.}
  \label{fig:relative-dist}
\end{figure}

The center distance $\lVert c_u - c_v \rVert_2$ alone conflates pairs of very different scales: a large ball with a large center distance may still overlap its neighbor, while a small ball may already be separated at the same distance, as illustrated in Fig.~\ref{fig:relative-dist}. We therefore normalize the center distance by the sum of the two radii and use this relative geometric distance in place of the raw one.

Let $D(u,v) = \lVert c_u - c_v \rVert_2 / (r_u + r_v)$. Combining this scale-normalized distance with the shared-neighborhood density yields the edge weight.

\begin{definition}[Edge Weight]
\label{def:W_uv}
For each admitted edge $(u,v) \in E$, the weight $W(u,v)$ balances the relative geometric distance $D(u,v)$ against the shared-neighborhood density $\rho(u,v)$, so that overlapping ball pairs bridged by dense witness nodes receive small weights.
\end{definition}
\begin{equation}
W(u,v) = \frac{D(u,v)}{\rho(u,v)} = \frac{\lVert c_u - c_v \rVert_2}{(r_u + r_v)\, \rho(u,v)}, \qquad (u,v) \in E.
\label{eq:W_uv}
\end{equation}
Small $W(u,v)$ indicates stronger connections. MSF edges are examined in descending order of weight and removed when the cutting conditions in Section~\ref{subsec:mst} are satisfied.

Algorithm~\ref{alg:gb_graph} summarizes the construction of $G=(V,E,W)$.

\begin{algorithm}[!t]
\caption{Granular Ball Graph Construction}
\label{alg:gb_graph}
\begin{algorithmic}[1]
\Require Granular balls $\{B_j\}_{j=1}^{M}$, representatives $\mathbf{P}$, density $\rho(\cdot)$, mapping $\mathit{gb}(\cdot)$, KNN $\mathrm{NN}_k$ on $\mathbf{P}$ (reused from Alg.~\ref{alg:gb_gen})
\Ensure Weighted sparse graph $G=(V,E,W)$ with $V=\{B_j\}_{j=1}^{M}$
\If{$M=1$}
    \State \Return $G$ with a single node and $E\gets\emptyset$
\EndIf
\State Initialize $E\gets\emptyset$; empty map $\rho(u,v)\gets 0$
\For{each $p_i\in\mathbf{P}$}
    \State $L(p_i)\gets\{\mathit{gb}(p_i)\}\cup\{\mathit{gb}(p_t)\mid p_t\in\mathrm{NN}_k(p_i)\}$
\EndFor
\For{each $p_i\in\mathbf{P}$}
    \For{each unordered pair $(u,v)\subseteq L(p_i)$ with $u<v$}
        \If{$(u,v)\notin E$}
            \State Add $(u,v)$ to $E$
        \EndIf
        \State $\rho(u,v)\gets\rho(u,v)+\rho(p_i)$ \Comment{accumulate shared-neighborhood density}
    \EndFor
\EndFor
\For{each $(u,v)\in E$}
    \State Compute $D(u,v)=\lVert c_u-c_v\rVert_2/(r_u+r_v)$
    \State Compute $W(u,v)=D(u,v)/\rho(u,v)$
\EndFor
\State \Return $G=(V,E,W)$
\end{algorithmic}
\end{algorithm}

\subsection{MSF Partition and Label Propagation on Granular Ball Graph}
\label{subsec:mst}

Given the sparse granular ball graph $G=(V,E,W)$ built in Section~\ref{subsec:graph}, we partition $G$ into $\widehat{K}$ connected components, each corresponding to one cluster, where $K$ is the target cluster number and $\widehat{K}$ is the number obtained by the cutting procedure below.

Let $T=(V,E_T,W_T)$ denote a minimum spanning forest of $G$; since $G$ may be disconnected, $T$ in general consists of several trees, one per connected component of $G$. Each tree is rooted, and for every non-root ball $B_j$ we denote its parent by $\mathit{pa}(j)$.

\begin{definition}[Component Size]
\label{def:n_load}
Let $w_j$ be the size weight of ball $B_j$. For any subset $S \subseteq \{1, \ldots, M\}$ of ball indices, its component size is
\end{definition}
\begin{equation}
n(S) = \sum_{j\in S} w_j, \qquad n_0 = \sum_{j=1}^{M} w_j.
\label{eq:sample_load}
\end{equation}

Normally, $w_j=|B_j|$ counts representatives, giving $n_0=|\mathbf{P}|$. When $|\mathbf{P}|<1000$, representatives are used directly as balls, and $w_j$ counts the raw samples assigned to representative $p_j$, giving $n_0=N$. With $\tau=0.018$, the minimum size threshold is $n_{\min}=\max\{1,\operatorname{round}(\tau n_0)\}$. For a candidate non-root edge $(j, \mathit{pa}(j))$ in the current forest $T$, define the two ball-index sets
\begin{equation}
\begin{aligned}
S_j &= \{\, t \mid B_t \in T\text{-subtree at } B_j \,\}, \\
C_j &= \{\, t \mid B_t \in T\text{-component of } B_j \,\},
\end{aligned}
\label{eq:S_and_C}
\end{equation}
with $S_j, C_j \subseteq \{1,\ldots,M\}$ and $S_j \subseteq C_j$. Both sets refer to the current forest after any previous cuts; removing the candidate edge separates $S_j$ from $C_j \setminus S_j$.

\begin{definition}[Size-Constrained Cut Rule]
\label{def:cut_rule}
The edge $(j, \mathit{pa}(j))$ is cuttable only when both resulting components have size greater than $n_{\min}$:
\end{definition}
\begin{equation}
n(S_j) > n_{\min}
\quad \text{and} \quad
n(C_j) - n(S_j) > n_{\min}.
\label{eq:cut_rule}
\end{equation}
The non-root edges of $T$ are examined one by one in descending order of $W_T(j, \mathit{pa}(j))$. For the current edge, we check Eq.~(\ref{eq:cut_rule}) on the two sides that the cut would produce; if it holds, we remove the edge and update the subtree sizes along the affected ancestor path. Cutting stops when the component count reaches $K$ or all candidate edges have been examined. Every ball $B_j$ then receives a label $l_j \in \{1, \ldots, \widehat{K}\}$ shared within its resulting component.

Once the ball-level partition is complete, we propagate the labels back to raw samples through $\mathit{rep}(\cdot)$ and $\mathit{gb}(\cdot)$. The final cluster label of $x_i$ is
\begin{equation}
y_i = l_{\mathit{gb}(p_{\mathit{rep}(i)})},
\qquad i = 1, 2, \ldots, N,
\label{eq:label_prop}
\end{equation}
which yields the sample-level cluster label vector $\mathbf{y} = [y_1, \ldots, y_N]^{\top}$. Algorithm~\ref{alg:msf_partition} summarizes the procedure.

\begin{algorithm}[!t]
\caption{MSF Partition and Label Propagation}
\label{alg:msf_partition}
\begin{algorithmic}[1]
\Require Graph $G=(V,E,W)$, mappings $\mathit{rep}(\cdot), \mathit{gb}(\cdot)$, ball weights $\{w_j\}$, sample count $N$, target $K$, threshold $\tau=0.018$
\Ensure Cluster label vector $\mathbf{y}=[y_1,\ldots,y_N]^{\top}$
\State Build the minimum spanning forest $T=(V,E_T,W_T)$ on $G$; set $\widehat{K}$ to its number of trees
\State Root each tree of $T$; record parent $\mathit{pa}(j)$ and edge weight $W_T(j,\mathit{pa}(j))$ for every non-root $B_j$
\State Set $n_{\min}=\max\{1,\operatorname{round}(\tau n_0)\}$ using Eq.~(\ref{eq:sample_load}); accumulate $w_j$ bottom-up to obtain $n(S_j)$ and $n(C_j)$
\State Sort non-root edges in descending order of $W_T(j,\mathit{pa}(j))$
\For{each edge $(j,\mathit{pa}(j))$ in sorted order}
    \If{$\widehat{K}\geq K$}
        \State \textbf{break}
    \EndIf
    \If{$n(S_j)>n_{\min}$ \textbf{and} $n(C_j)-n(S_j)>n_{\min}$}
        \State Remove $(j,\mathit{pa}(j))$ from $T$; update ancestor subtree sizes; $\widehat{K}\gets\widehat{K}+1$
    \EndIf
\EndFor
\State Assign the same $l_j\in\{1,\ldots,\widehat{K}\}$ to all $B_j$ within one connected component
\For{$i=1,2,\ldots,N$}
    \State $y_i\gets l_{\mathit{gb}(p_{\mathit{rep}(i)})}$ \Comment{propagate}
\EndFor
\State \Return $\mathbf{y}$
\end{algorithmic}
\end{algorithm}

\subsection{Complexity Analysis}
\label{subsec:complexity}

Let $N$ denote the number of raw samples, $|\mathbf{P}|$ the number of local density representatives, $M$ the number of granular balls, and $|E|$ the number of edges in the granular ball graph. The neighborhood scale used on $\mathbf{P}$ is $k=\lceil\log_2|\mathbf{P}|\rceil$; the KNN scale used inside the LDP peak search on $\mathbf{X}$ is a small constant and is absorbed into the constants of $O$-notation below.

\emph{Step 1: Granular ball generation.} Let $T_{\mathrm{search}}$ denote the cost of LDP extraction and nearest-neighbor searches on $\mathbf{P}$. Sorting representatives by $\mathit{nb}$ costs $O(|\mathbf{P}|\log |\mathbf{P}|)$; computing $S$ and $\mathit{nb}$ costs $O(|\mathbf{P}| k)$; sorting the expansion candidates by $\mathrm{ED}$ costs $O(|\mathbf{P}| k\log k)$. Step 1 therefore costs $O(T_{\mathrm{search}} + |\mathbf{P}|\log^2 |\mathbf{P}|)$.

\emph{Step 2: Granular ball graph construction.} Accumulating $\rho$ from the neighborhood relations of representatives costs $O(|\mathbf{P}| k^2)$, and computing the edge weights $W = D/\rho$ costs $O(|E|)$. Each representative contributes $O(k^2)$ candidate ball pairs, so $|E|=O(|\mathbf{P}|k^2)$. Step 2 costs $O(|\mathbf{P}|\log^2 |\mathbf{P}| + |E|)$.

\emph{Step 3: MSF partition and label propagation.} Building the MSF costs $O(|E|\log M)$. Edge sorting and forest labeling cost $O(M\log M)$. A candidate check may traverse an ancestor path of length $O(M)$, so forest initialization and cutting cost $O(M^2)$ in the worst case. Label propagation to raw samples costs $O(N)$. Step 3 therefore costs $O(|E|\log M + M\log M + M^2 + N)$.

Summing the three stages gives the total cost of LDP-GB-MST:
\begin{equation}
\begin{aligned}
T_{\mathrm{total}}
= O\bigl(
&T_{\mathrm{search}}
+|\mathbf{P}|\log |\mathbf{P}|
+|\mathbf{P}| k\log k \\
&+|\mathbf{P}| k^2
+|E|\log M
+M\log M + M^2
+N
\bigr).
\end{aligned}
\label{eq:complexity_total}
\end{equation}

Using $k=\lceil\log_2|\mathbf{P}|\rceil$, $M\leq|\mathbf{P}|$, and $|E|=O(|\mathbf{P}|k^2)$, Eq.~(\ref{eq:complexity_total}) gives
\begin{equation}
T_{\mathrm{total}} = O\bigl(T_{\mathrm{search}} + |\mathbf{P}|\log^3|\mathbf{P}| + M^2 + N\bigr).
\label{eq:complexity_simplified}
\end{equation}
When $T_{\mathrm{search}}=O(N\log N)$, $|\mathbf{P}|=O(N/\log^2 N)$, and $M=O(\sqrt{N\log N})$, the total cost reduces to $O(N\log N)$.

\section{Experiment}
\label{sec:exp}

We evaluate LDP-GB-MST against 12 representative baselines on 25 datasets.

\subsection{Experimental Setup}
\label{subsec:setup}

\textit{Datasets.} The experiments use 16 synthetic datasets and 9 real datasets. The synthetic datasets include the small two-dimensional datasets AGG, Flame, 2G, and S1, the medium-scale two-dimensional dataset SF, the 1024-dimensional dataset D1024, eight two-dimensional datasets TB, CC, CG, TC, SL, RN, FL, and DM containing approximately $10^6$--$10^7$ samples, and CC\_100M and CG\_100M, each containing $10^8$ two-dimensional samples.

The real datasets include the handwritten digit data USPS, MNIST, and PenDigits, the object images COIL20, the face images JAFFE, the cell images cell, the palmprint data Palm, the speech data Isolet, and the hyperspectral remote sensing data Salinas. Table~\ref{tab:datasets} lists the category, sample size $N$, feature dimension $d$, and ground-truth number of clusters $K$ for each dataset.

\begin{table}[!htbp]
\renewcommand{\arraystretch}{1.0}
\caption{Statistics of the 25 datasets: $N$, $d$, and $K$ denote sample count, feature dimension, and ground-truth cluster number, respectively.}
\label{tab:datasets}
\centering
\scriptsize
\setlength{\tabcolsep}{4pt}
\begin{tabular}{llrrr}
\toprule
Type & Dataset & $N$ & $d$ & $K$ \\
\midrule
\multirow{16}{*}{Synthetic} & AGG & 788 & 2 & 7 \\
 & Flame & 240 & 2 & 2 \\
 & 2G & 600 & 2 & 2 \\
 & S1 & 5,000 & 2 & 15 \\
 & D1024 & 1,024 & 1024 & 16 \\
 & SF & 32,768 & 2 & 4 \\
 & TB & 1,048,576 & 2 & 2 \\
 & CC & 1,048,576 & 2 & 3 \\
 & CG & 1,048,576 & 2 & 11 \\
 & TC & 10,000,000 & 2 & 3 \\
 & SL & 10,000,000 & 2 & 5 \\
 & RN & 9,999,996 & 2 & 12 \\
 & FL & 5,384,610 & 2 & 13 \\
 & DM & 10,000,000 & 2 & 2 \\
 & CC\_100M & 100,000,000 & 2 & 3 \\
 & CG\_100M & 100,000,000 & 2 & 11 \\
\midrule
\multirow{9}{*}{Real} & cell & 8,681 & 2 & 20 \\
 & PenDigits & 10,992 & 16 & 10 \\
 & COIL20 & 1,440 & 1024 & 20 \\
 & Isolet & 1,560 & 617 & 26 \\
 & JAFFE & 213 & 1024 & 10 \\
 & Palm & 2,000 & 256 & 100 \\
 & USPS & 9,298 & 256 & 10 \\
 & MNIST & 10,000 & 784 & 10 \\
 & Salinas & 54,129 & 204 & 16 \\
\bottomrule
\end{tabular}
\end{table}

\begin{table*}[!tb]
\renewcommand{\arraystretch}{0.95}
\caption{Clustering quality (NMI/ARI) on 15 datasets with $N<10^6$; \textbf{bold} marks the best value per row. ``---'' denotes an out-of-memory (OOM) failure.}
\label{tab:nmiari}
\centering
\tiny
\setlength{\tabcolsep}{2.5pt}
\begin{tabular}{llccccccccccccc}
\toprule
Dataset & Metric & LDP-GB-MST & FAST-LDP-MST & GBUSC & USPEC & FSC-PLGB & GBDP & GBK-DPC & BlockDPC & KS-FDPC & FDPAN & FSSC & GBSC & FDBC \\
\midrule
\multirow{2}{*}{AGG} & NMI & 0.983 & 0.983 & 0.971 & 0.971 & 0.944 & 0.817 & 0.921 & 0.825 & \textbf{0.996} & 0.286 & 0.839 & 0.390 & 0.789 \\
 & ARI & 0.990 & 0.990 & 0.973 & 0.973 & 0.919 & 0.697 & 0.864 & 0.750 & \textbf{0.998} & 0.215 & 0.681 & 0.361 & 0.608 \\
\multirow{2}{*}{Flame} & NMI & 0.933 & 0.933 & 0.899 & 0.024 & 0.875 & 0.564 & 0.833 & 0.345 & \textbf{0.936} & 0.000 & 0.520 & 0.341 & 0.888 \\
 & ARI & \textbf{0.967} & \textbf{0.967} & 0.950 & 0.013 & 0.934 & 0.665 & 0.902 & 0.290 & \textbf{0.967} & -0.004 & 0.599 & 0.378 & 0.934 \\
\multirow{2}{*}{2G} & NMI & \textbf{1.000} & \textbf{1.000} & \textbf{1.000} & 0.000 & 0.984 & 0.984 & 0.984 & 0.984 & 0.984 & 0.984 & 0.000 & 0.984 & 0.149 \\
 & ARI & \textbf{1.000} & \textbf{1.000} & \textbf{1.000} & 0.000 & 0.993 & 0.993 & 0.993 & 0.993 & 0.993 & 0.993 & 0.000 & 0.993 & 0.041 \\
\multirow{2}{*}{S1} & NMI & 0.988 & \textbf{0.989} & 0.988 & 0.987 & 0.986 & 0.952 & 0.973 & 0.986 & 0.775 & 0.986 & 0.983 & 0.980 & 0.885 \\
 & ARI & 0.987 & \textbf{0.989} & 0.988 & 0.988 & 0.987 & 0.895 & 0.968 & 0.986 & 0.430 & 0.985 & 0.981 & 0.980 & 0.612 \\
\multirow{2}{*}{D1024} & NMI & \textbf{1.000} & \textbf{1.000} & \textbf{1.000} & \textbf{1.000} & \textbf{1.000} & \textbf{1.000} & 0.834 & \textbf{1.000} & \textbf{1.000} & --- & 0.764 & 0.889 & 0.897 \\
 & ARI & \textbf{1.000} & \textbf{1.000} & \textbf{1.000} & \textbf{1.000} & \textbf{1.000} & \textbf{1.000} & 0.568 & \textbf{1.000} & \textbf{1.000} & --- & 0.282 & 0.683 & 0.579 \\
\multirow{2}{*}{SF} & NMI & \textbf{0.944} & 0.941 & 0.764 & 0.716 & 0.796 & 0.613 & 0.935 & 0.565 & 0.002 & 0.902 & 0.654 & 0.684 & 0.395 \\
 & ARI & \textbf{0.973} & 0.971 & 0.711 & 0.644 & 0.748 & 0.465 & 0.965 & 0.536 & 0.000 & 0.940 & 0.598 & 0.626 & 0.139 \\
\multirow{2}{*}{cell} & NMI & 0.911 & 0.719 & 0.926 & 0.925 & \textbf{0.928} & 0.864 & 0.827 & 0.793 & 0.920 & 0.917 & 0.863 & 0.526 & 0.831 \\
 & ARI & 0.744 & 0.447 & 0.772 & 0.768 & \textbf{0.775} & 0.613 & 0.587 & 0.502 & 0.762 & 0.724 & 0.625 & 0.244 & 0.511 \\
\multirow{2}{*}{PenDigits} & NMI & 0.784 & 0.781 & \textbf{0.810} & 0.800 & 0.809 & 0.734 & 0.592 & 0.590 & 0.034 & 0.521 & 0.640 & 0.597 & 0.576 \\
 & ARI & \textbf{0.772} & 0.671 & 0.712 & 0.666 & 0.724 & 0.591 & 0.468 & 0.433 & 0.000 & 0.324 & 0.457 & 0.426 & 0.250 \\
\multirow{2}{*}{COIL20} & NMI & 0.905 & 0.840 & 0.848 & \textbf{0.936} & 0.864 & 0.691 & 0.612 & 0.626 & 0.904 & --- & 0.789 & 0.262 & 0.703 \\
 & ARI & \textbf{0.819} & 0.599 & 0.717 & 0.802 & 0.751 & 0.319 & 0.252 & 0.318 & 0.606 & --- & 0.610 & 0.020 & 0.260 \\
\multirow{2}{*}{Isolet} & NMI & 0.761 & 0.694 & 0.761 & \textbf{0.804} & 0.765 & 0.728 & 0.653 & 0.670 & 0.759 & --- & 0.045 & 0.438 & 0.777 \\
 & ARI & 0.575 & 0.482 & 0.542 & \textbf{0.584} & 0.540 & 0.499 & 0.335 & 0.381 & 0.395 & --- & 0.002 & 0.160 & 0.548 \\
\multirow{2}{*}{JAFFE} & NMI & 0.855 & 0.877 & 0.886 & \textbf{0.956} & 0.898 & 0.732 & 0.764 & 0.854 & 0.915 & --- & 0.838 & 0.652 & 0.846 \\
 & ARI & 0.829 & 0.777 & 0.790 & \textbf{0.923} & 0.800 & 0.430 & 0.535 & 0.708 & 0.808 & --- & 0.710 & 0.368 & 0.716 \\
\multirow{2}{*}{Palm} & NMI & 0.756 & 0.735 & 0.926 & 0.954 & 0.940 & 0.776 & 0.831 & 0.813 & \textbf{0.959} & --- & 0.901 & 0.508 & 0.927 \\
 & ARI & 0.678 & 0.420 & 0.730 & \textbf{0.811} & 0.784 & 0.413 & 0.472 & 0.463 & 0.764 & --- & 0.696 & 0.092 & 0.708 \\
\multirow{2}{*}{USPS} & NMI & 0.658 & \textbf{0.791} & 0.787 & 0.780 & 0.783 & 0.243 & 0.260 & 0.365 & 0.263 & 0.013 & 0.704 & 0.434 & 0.736 \\
 & ARI & 0.683 & \textbf{0.776} & 0.712 & 0.649 & 0.647 & 0.071 & 0.087 & 0.215 & 0.071 & 0.009 & 0.587 & 0.280 & 0.582 \\
\multirow{2}{*}{MNIST} & NMI & \textbf{0.748} & 0.674 & 0.677 & 0.723 & 0.678 & 0.302 & 0.234 & 0.242 & 0.003 & 0.013 & 0.528 & 0.233 & 0.633 \\
 & ARI & \textbf{0.670} & 0.578 & 0.554 & 0.630 & 0.545 & 0.080 & 0.091 & 0.085 & 0.000 & 0.005 & 0.358 & 0.106 & 0.483 \\
\multirow{2}{*}{Salinas} & NMI & 0.836 & 0.837 & \textbf{0.848} & 0.847 & 0.847 & 0.769 & 0.589 & 0.765 & 0.003 & 0.470 & 0.691 & --- & 0.708 \\
 & ARI & \textbf{0.701} & 0.696 & 0.662 & 0.660 & 0.658 & 0.564 & 0.373 & 0.583 & 0.000 & 0.179 & 0.453 & --- & 0.442 \\
\bottomrule
\end{tabular}
\end{table*}

\begin{table*}[!tb]
\renewcommand{\arraystretch}{0.95}
\caption{Running time (s) on 15 datasets with $N<10^6$; \textbf{bold} marks the shortest time per row. ``---'' denotes an out-of-memory (OOM) failure.}
\label{tab:time}
\centering
\tiny
\setlength{\tabcolsep}{2.5pt}
\begin{tabular}{lccccccccccccc}
\toprule
Dataset & LDP-GB-MST & FAST-LDP-MST & GBUSC & USPEC & FSC-PLGB & GBDP & GBK-DPC & BlockDPC & KS-FDPC & FDPAN & FSSC & GBSC & FDBC \\
\midrule
AGG & 0.008 & \textbf{0.005} & 0.024 & 0.099 & 0.033 & 2.025 & 0.043 & 1.538 & 0.014 & 0.047 & 0.226 & 0.952 & 0.124 \\
Flame & 0.004 & \textbf{0.003} & 0.013 & 0.010 & 0.013 & 2.012 & 0.012 & 0.153 & \textbf{0.003} & 0.018 & 0.016 & 0.820 & 0.018 \\
2G & 0.005 & \textbf{0.004} & 0.018 & 0.096 & 0.025 & 2.023 & 0.027 & 0.935 & 0.007 & 0.029 & 0.062 & 0.948 & 0.062 \\
S1 & \textbf{0.017} & 0.024 & 0.488 & 0.428 & 0.249 & 2.151 & 0.405 & 13.991 & 0.145 & 0.254 & 0.602 & 10.508 & 1.299 \\
D1024 & 0.132 & 0.519 & 0.291 & 0.539 & 0.590 & 3.468 & 0.195 & 1.562 & \textbf{0.102} & --- & 0.561 & 1.259 & 0.500 \\
SF & \textbf{0.086} & 0.185 & 0.490 & 0.758 & 0.307 & 2.556 & 14.764 & 171.890 & 13.530 & 15.502 & 5.804 & 440.770 & 12.930 \\
cell & \textbf{0.037} & 0.062 & 0.455 & 0.588 & 0.248 & 2.203 & 1.020 & 26.376 & 1.077 & 0.943 & 1.119 & 14.177 & 2.842 \\
PenDigits & \textbf{0.103} & 0.162 & 0.489 & 0.684 & 0.364 & 2.336 & 1.006 & 35.915 & 0.791 & 1.413 & 2.173 & 44.985 & 3.003 \\
COIL20 & 0.131 & 0.817 & 0.292 & 0.530 & 0.188 & 2.704 & 1.227 & 2.955 & \textbf{0.115} & --- & 0.603 & 3.603 & 1.151 \\
Isolet & 0.137 & 0.603 & 0.219 & 0.412 & 0.168 & 2.389 & 0.951 & 3.296 & \textbf{0.090} & --- & 0.514 & 1.750 & 1.022 \\
JAFFE & 0.047 & 0.060 & 0.025 & 0.041 & 0.027 & 2.101 & 0.069 & 0.132 & \textbf{0.014} & --- & 0.049 & 0.843 & 0.063 \\
Palm & 0.184 & 0.417 & 0.195 & 0.396 & 0.218 & 2.219 & 0.645 & 5.091 & \textbf{0.080} & --- & 0.838 & 2.369 & 4.032 \\
USPS & \textbf{0.243} & 2.545 & 1.008 & 1.377 & 0.667 & 2.990 & 7.577 & 29.063 & 1.482 & 0.883 & 2.693 & 33.188 & 6.734 \\
MNIST & \textbf{0.920} & 9.289 & 2.191 & 3.151 & 1.228 & 6.546 & 39.519 & 33.244 & 6.005 & 2.072 & 4.920 & 83.295 & 7.880 \\
Salinas & 4.403 & 9.965 & 1.188 & 1.659 & \textbf{0.969} & 7.042 & 27.547 & 400.620 & 43.670 & 19.641 & 15.096 & --- & 43.007 \\
\bottomrule
\end{tabular}
\end{table*}

\textit{Compared methods.} We selected 12 representative clustering methods as baselines, covering density-peak-based methods, granular ball-based methods, and anchor-graph and bipartite-graph-based scalable methods. On the two datasets with 100 million samples, comparisons are conducted with five baselines, as detailed in Section~\ref{subsec:large_scale}.

The density-peak-based methods and their scalable variants include FAST-LDP-MST~\cite{qiu2023fastldpmst}, BlockDPC~\cite{wang2026blockdpc}, KS-FDPC~\cite{li2023ksfdpc}, and FDPAN~\cite{ding2025fdpan}. Like LDP-GB-MST, this group organizes data using local density information; among them FAST-LDP-MST is the most direct baseline for comparing the effect of introducing granular ball modeling and granular ball graph partitioning on top of local density representatives.

The granular ball-based methods include GBUSC~\cite{cheng2024gbusc}, FSC-PLGB~\cite{cheng2026fscplgb}, GBDP~\cite{cheng2024gbdp}, GBK-DPC~\cite{ni2026gbkdpc}, and GBSC~\cite{xie2023gbsc}. GBUSC uses ball centers as anchors for spectral clustering, and FSC-PLGB guides ball splitting with pseudo-labels. GBDP and GBK-DPC select centers from decision graphs based on ball densities, while GBSC constructs a similarity matrix over the balls for spectral clustering.

The anchor-graph and bipartite-graph based scalable methods include USPEC~\cite{huang2020uspec}, FSSC~\cite{wang2022fssc}, and FDBC~\cite{nie2024fdbc}. USPEC combines random selection and K-means to obtain representatives for spectral clustering. FSSC selects anchors using balanced K-means-based hierarchical K-means~\cite{nie2022bkhk} and performs self-supervised clustering on a bipartite graph. FDBC directly solves the bipartite graph partitioning problem without eigendecomposition.

All comparison methods used the implementations released by their authors.

\textit{Evaluation protocol and parameters.} All experiments run on a computer with a 16-core Intel Core i7-13700 CPU and 64~GB of RAM, with MATLAB implementations running under MATLAB R2024a. Clustering quality is measured by normalized mutual information (NMI)~\cite{strehl2002nmi} and adjusted Rand index (ARI)~\cite{hubert1985ari}; running time is reported in seconds. The target number of clusters $K$ is set to the ground-truth cluster number of each dataset for methods that require it, and each method is run independently 5 times with the average reported. Out-of-memory (OOM) failures are marked ``---''.

The density-tuning parameter $\beta$ and the granular ball expansion threshold $\theta$ of LDP-GB-MST were fixed to $\beta=0.3$ and $\theta=1.8$ on all datasets. The neighborhood sizes for granular ball generation and for the granular ball graph were set to $k=\lceil\log_2 |\mathbf{P}|\rceil$, determined by the number of local density representatives $|\mathbf{P}|$. The size threshold ratio for MSF partitioning was fixed to $\tau=0.018$, consistent with the empirical setting of the LDP-MST family~\cite{cheng2021ldpmst,qiu2023fastldpmst}. The remaining baseline parameters followed the recommendations in the corresponding papers. On the 23 datasets with fewer than $10^8$ samples, when a candidate interval was provided, we selected the value yielding the highest ARI within that interval.


\subsection{Clustering Quality Comparison}
\label{subsec:results}

\begin{figure}[!htbp]
  \centering
  \captionsetup[subfigure]{font={scriptsize,bf}, labelfont=bf, skip=1pt}
  \begin{subfigure}[t]{0.31\columnwidth}\centering\includegraphics[width=\linewidth]{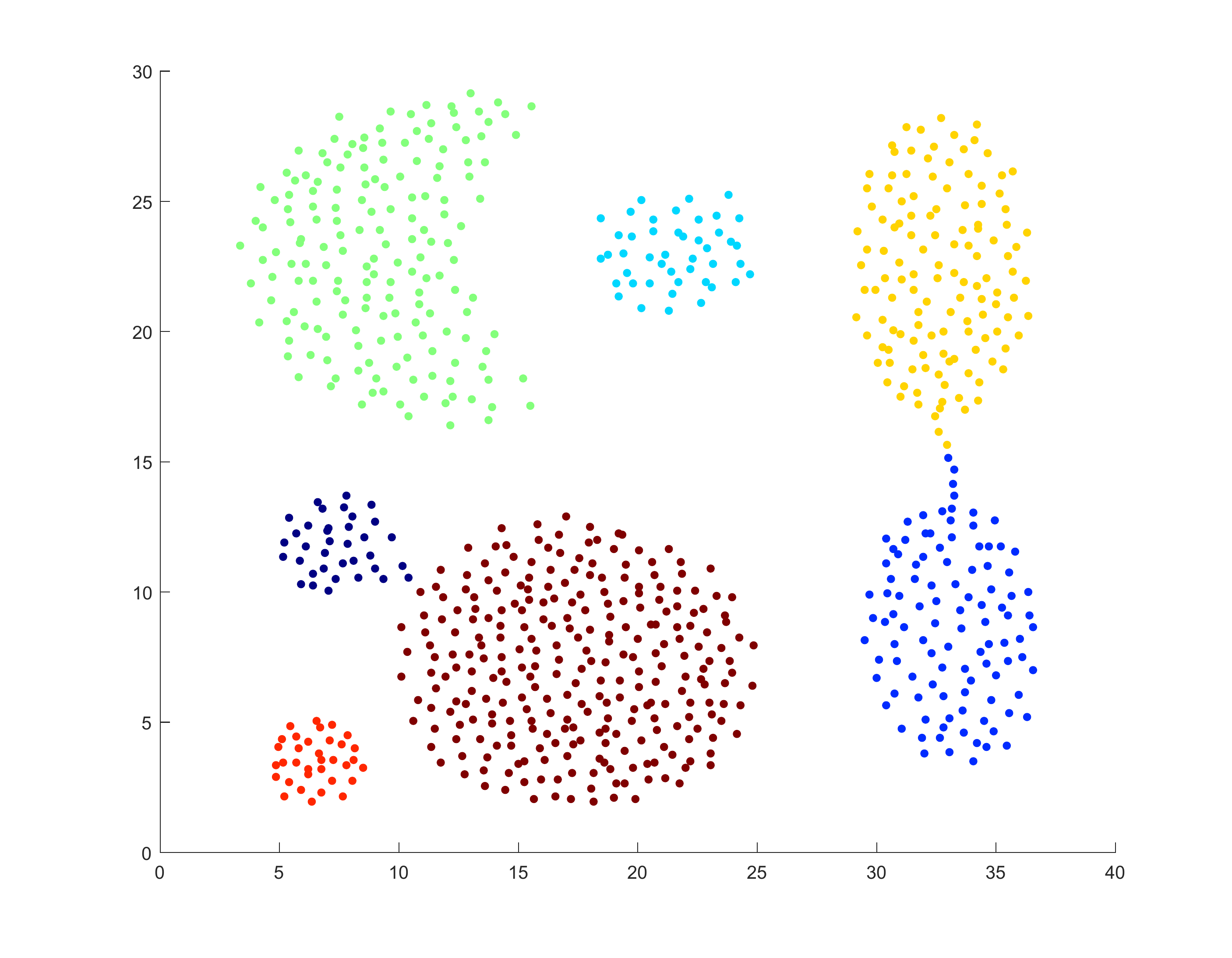}\caption{AGG}\end{subfigure}\hfill
  \begin{subfigure}[t]{0.31\columnwidth}\centering\includegraphics[width=\linewidth]{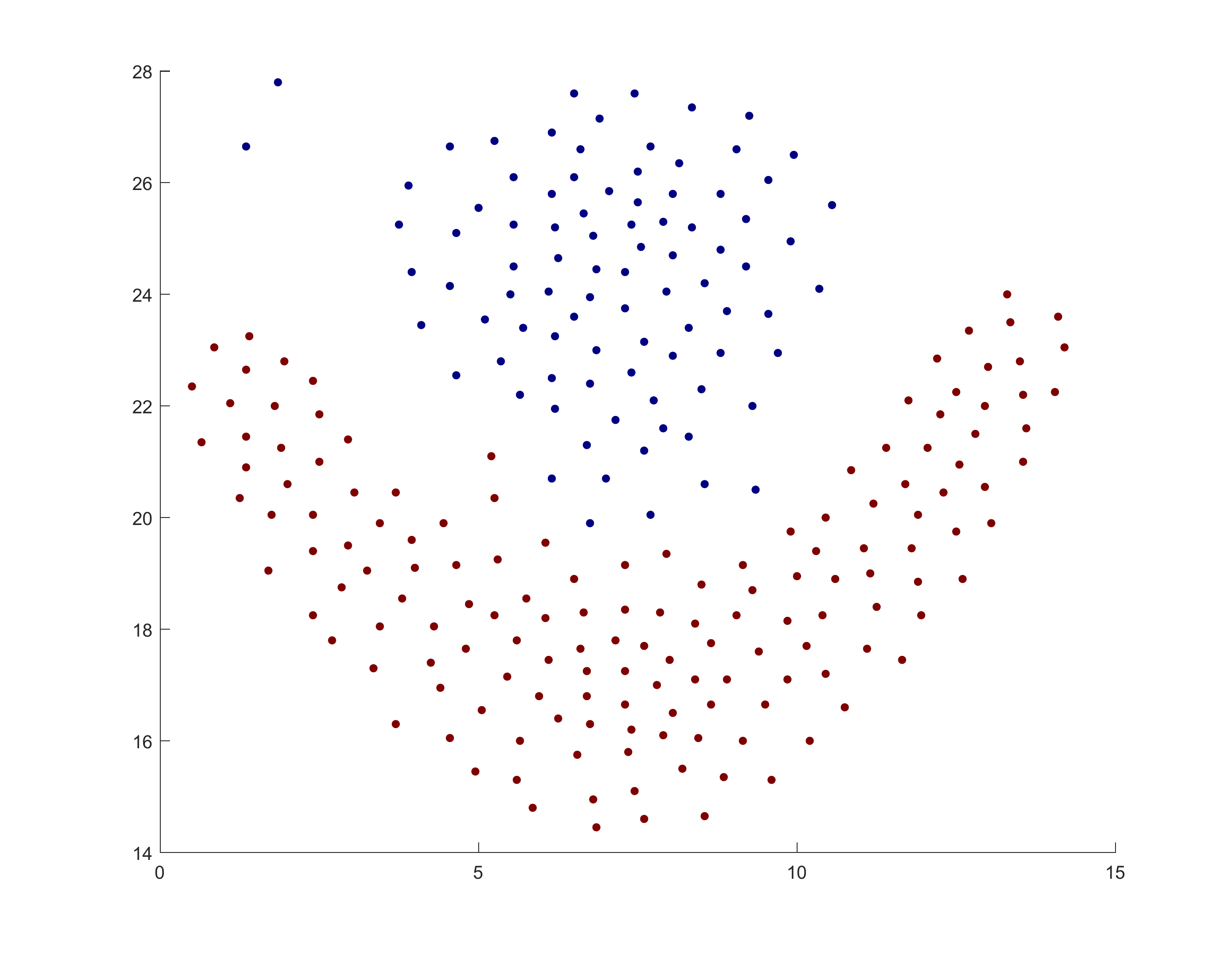}\caption{Flame}\end{subfigure}\hfill
  \begin{subfigure}[t]{0.31\columnwidth}\centering\includegraphics[width=\linewidth]{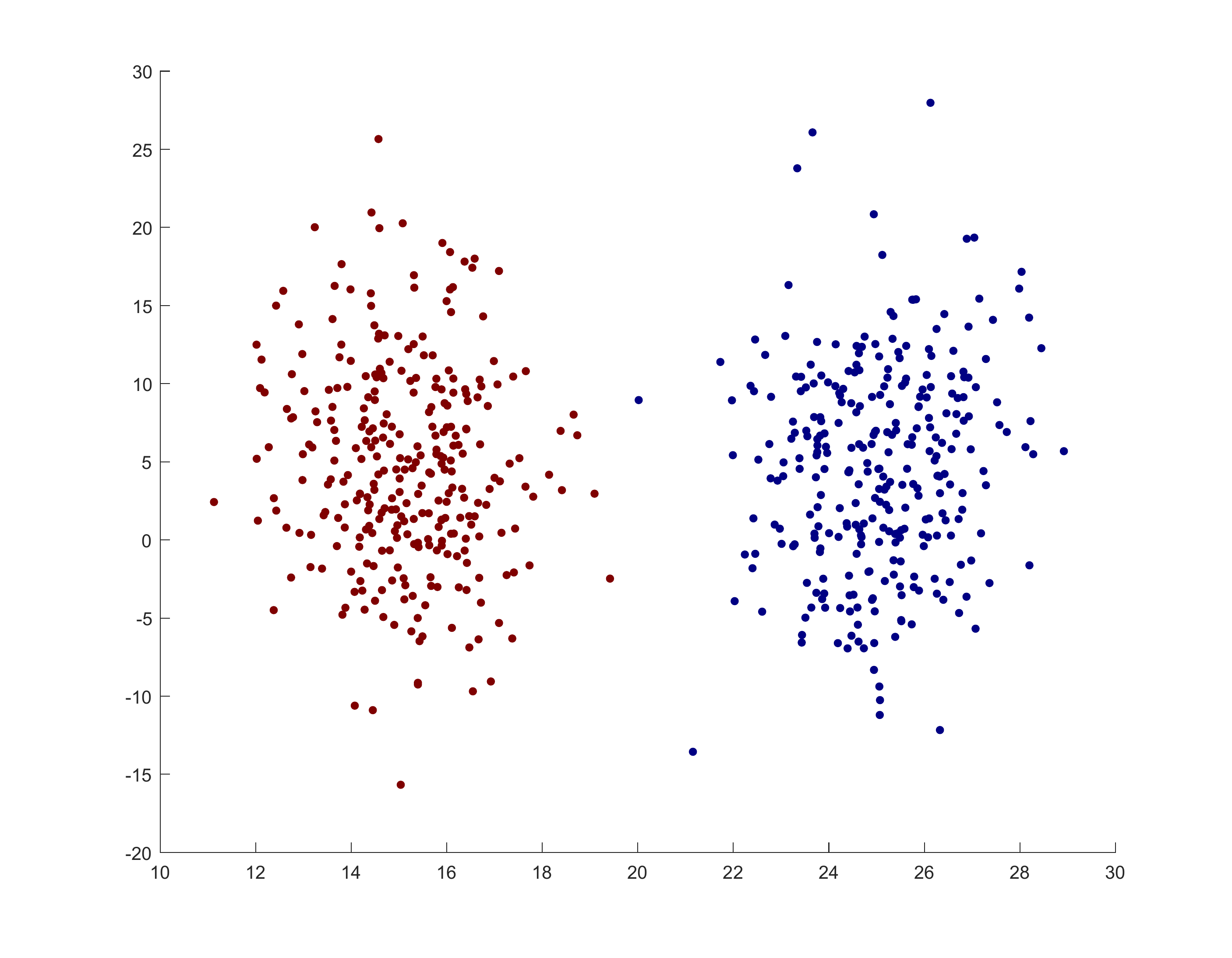}\caption{2G}\end{subfigure}\\[3pt]
  \begin{subfigure}[t]{0.31\columnwidth}\centering\includegraphics[width=\linewidth]{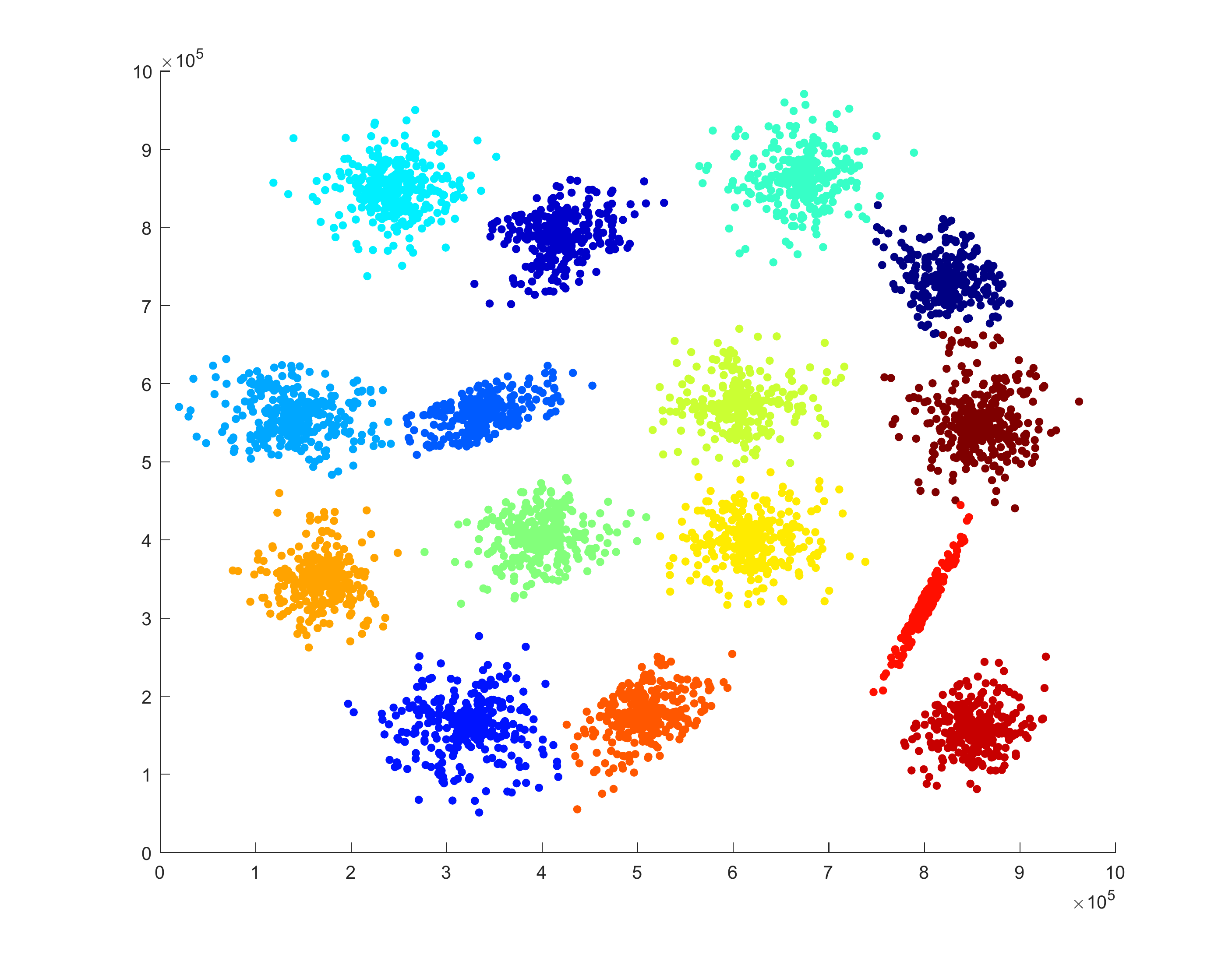}\caption{S1}\end{subfigure}\hfill
  \begin{subfigure}[t]{0.31\columnwidth}\centering\includegraphics[width=\linewidth]{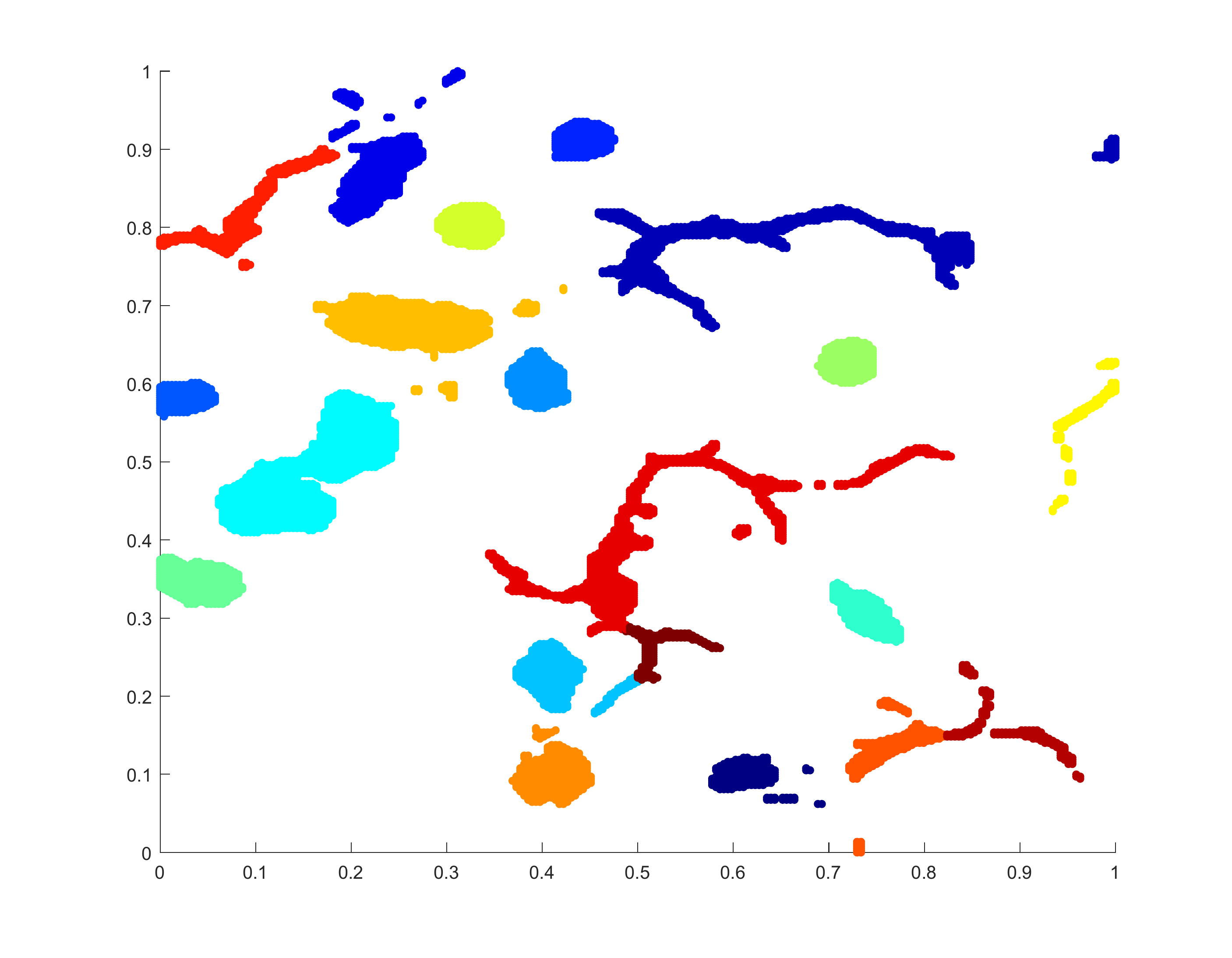}\caption{cell}\end{subfigure}\hfill
  \begin{subfigure}[t]{0.31\columnwidth}\centering\includegraphics[width=\linewidth]{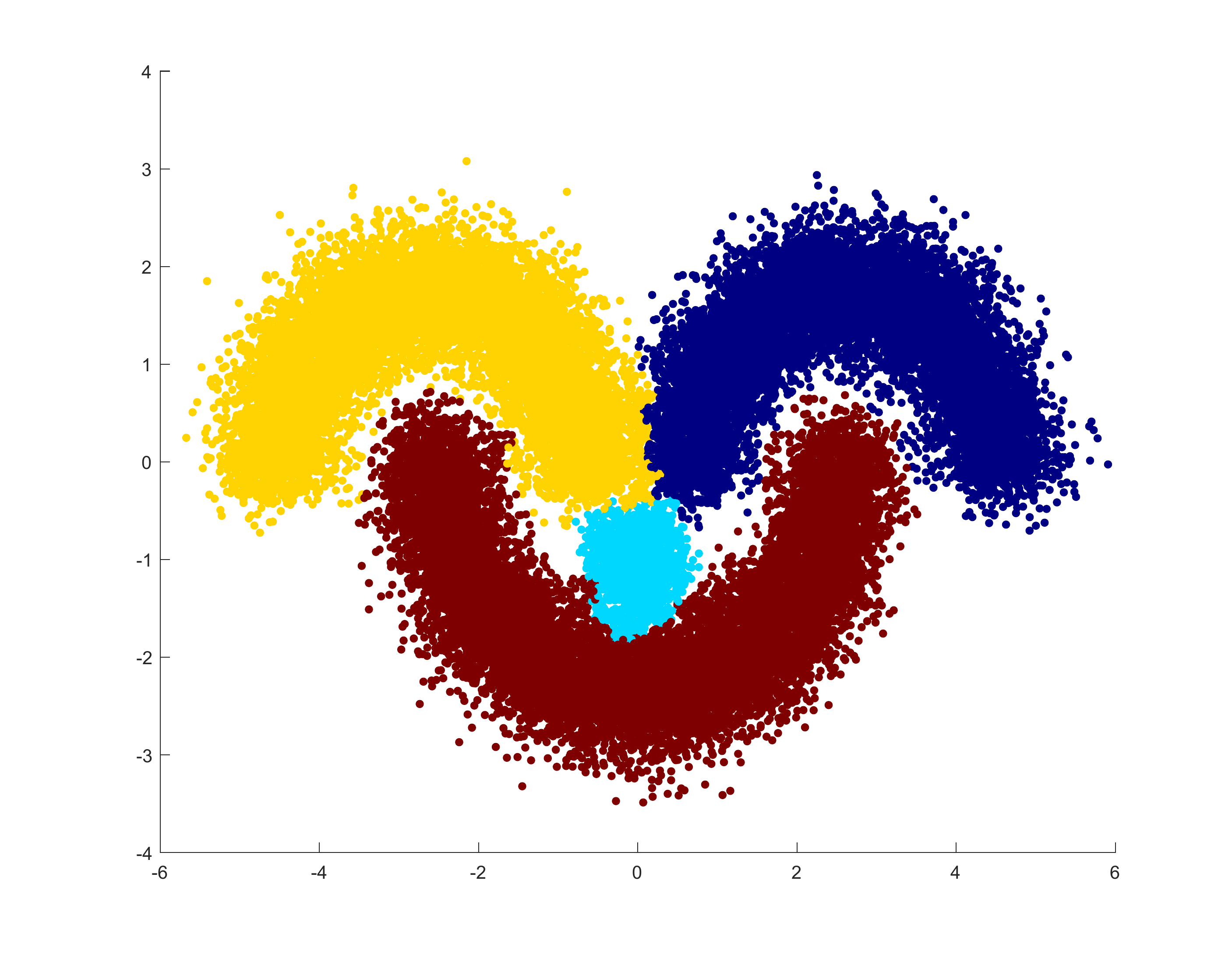}\caption{SF}\end{subfigure}
  \caption{LDP-GB-MST clustering results on six two-dimensional datasets with $N<10^6$. Each panel displays the complete dataset; colors distinguish cluster labels within that panel.}
  \label{fig:cluster-visualization}
\end{figure}

Table~\ref{tab:nmiari} reports clustering quality on the 15 datasets with fewer than $10^6$ samples; the corresponding running times are listed in Table~\ref{tab:time}. LDP-GB-MST achieves the best or tied-best NMI and ARI on 2G, D1024, SF, and MNIST, and the best or tied-best ARI on Flame, PenDigits, COIL20, and Salinas. Fig.~\ref{fig:cluster-visualization} shows its clustering results on the six two-dimensional datasets in this group.

On SF, LDP-GB-MST achieves an ARI of 0.973, close to 0.971 for FAST-LDP-MST and 0.965 for GBK-DPC, and higher than 0.711 for GBUSC and 0.748 for FSC-PLGB. The comparison on AGG favors a different density-based method: KS-FDPC achieves NMI and ARI of 0.996 and 0.998, compared with 0.983 and 0.990 for LDP-GB-MST.

On MNIST, LDP-GB-MST obtains NMI and ARI of 0.748 and 0.670, compared with 0.674 and 0.578 for FAST-LDP-MST. The anchor-based methods USPEC, FSSC, and FDBC obtain ARI scores of 0.630, 0.358, and 0.483, respectively. On COIL20, the two metrics favor different methods: LDP-GB-MST has the highest ARI of 0.819, whereas USPEC has the highest NMI of 0.936.

The advantage does not hold across all real datasets. On cell, FSC-PLGB obtains NMI and ARI of 0.928 and 0.775, compared with 0.911 and 0.744 for LDP-GB-MST. On JAFFE and Palm, USPEC achieves ARI of 0.923 and 0.811, above 0.829 and 0.678 for LDP-GB-MST. FAST-LDP-MST also gives a higher ARI on USPS, with 0.776 compared with 0.683.

\begin{table}[!htbp]
\renewcommand{\arraystretch}{0.95}
\caption{Clustering quality and running time on ten large-scale datasets. Numerical entries are means over five runs. \textbf{Bold} marks the best score or shortest time in each row before rounding. ``---'' denotes an out-of-memory failure.}
\label{tab:large_scale}
\centering
\tiny
\setlength{\tabcolsep}{2.5pt}
\begin{tabular}{llcccccc}
\toprule
Dataset & Metric & LDP-GB-MST & FAST-LDP-MST & GBUSC & USPEC & FSC-PLGB & GBDP \\
\midrule
\multirow{3}{*}{TB} & NMI & 0.968 & \textbf{0.972} & 0.966 & 0.960 & 0.963 & 0.965 \\
 & ARI & 0.987 & \textbf{0.989} & 0.986 & 0.983 & 0.984 & 0.985 \\
 & Time (s) & \textbf{2.914} & 19.409 & 4.641 & 3.693 & 3.642 & 12.072 \\
\multirow{3}{*}{CC} & NMI & \textbf{0.999} & \textbf{0.999} & \textbf{0.999} & \textbf{0.999} & \textbf{0.999} & 0.097 \\
 & ARI & \textbf{1.000} & \textbf{1.000} & \textbf{1.000} & \textbf{1.000} & \textbf{1.000} & -0.013 \\
 & Time (s) & \textbf{3.044} & 19.402 & 5.313 & 3.517 & 3.248 & 11.273 \\
\multirow{3}{*}{CG} & NMI & \textbf{0.954} & \textbf{0.954} & 0.851 & 0.825 & 0.818 & 0.683 \\
 & ARI & \textbf{0.974} & 0.973 & 0.622 & 0.573 & 0.555 & 0.388 \\
 & Time (s) & \textbf{2.995} & 13.371 & 26.983 & 10.798 & 12.034 & 12.085 \\
\multirow{3}{*}{TC} & NMI & \textbf{0.997} & \textbf{0.997} & 0.996 & 0.996 & 0.996 & 0.030 \\
 & ARI & \textbf{0.999} & \textbf{0.999} & 0.998 & \textbf{0.999} & \textbf{0.999} & 0.033 \\
 & Time (s) & 33.409 & 1472.680 & 49.345 & \textbf{31.845} & 43.233 & 97.954 \\
\multirow{3}{*}{SL} & NMI & \textbf{1.000} & \textbf{1.000} & 0.725 & 0.757 & 0.756 & 0.117 \\
 & ARI & \textbf{1.000} & \textbf{1.000} & 0.585 & 0.646 & 0.648 & 0.046 \\
 & Time (s) & \textbf{33.422} & 1322.960 & 59.209 & 62.024 & 56.650 & 97.521 \\
\multirow{3}{*}{RN} & NMI & \textbf{1.000} & \textbf{1.000} & 0.965 & 0.963 & 0.965 & 0.864 \\
 & ARI & \textbf{1.000} & \textbf{1.000} & 0.894 & 0.892 & 0.893 & 0.776 \\
 & Time (s) & 34.426 & 955.580 & 50.135 & 41.267 & \textbf{25.064} & 103.360 \\
\multirow{3}{*}{FL} & NMI & \textbf{1.000} & \textbf{1.000} & \textbf{1.000} & \textbf{1.000} & \textbf{1.000} & 0.802 \\
 & ARI & \textbf{1.000} & \textbf{1.000} & \textbf{1.000} & \textbf{1.000} & \textbf{1.000} & 0.596 \\
 & Time (s) & \textbf{16.452} & 247.080 & 20.134 & 20.733 & 22.227 & 53.088 \\
\multirow{3}{*}{DM} & NMI & \textbf{0.991} & \textbf{0.991} & 0.990 & 0.987 & \textbf{0.991} & 0.987 \\
 & ARI & \textbf{0.997} & \textbf{0.997} & \textbf{0.997} & 0.995 & \textbf{0.997} & 0.995 \\
 & Time (s) & 33.534 & 1547.580 & \textbf{21.489} & 31.645 & 42.820 & 96.269 \\
\multirow{3}{*}{CC\_100M} & NMI & \textbf{0.998} & \multicolumn{1}{c}{---} & 0.998 & \multicolumn{1}{c}{---} & 0.998 & 0.011 \\
 & ARI & \textbf{0.999} & \multicolumn{1}{c}{---} & 0.999 & \multicolumn{1}{c}{---} & 0.999 & 0.006 \\
 & Time (s) & 631.949 & \multicolumn{1}{c}{---} & \textbf{305.801} & \multicolumn{1}{c}{---} & 1227.820 & 1344.243 \\
\multirow{3}{*}{CG\_100M} & NMI & \textbf{0.948} & \multicolumn{1}{c}{---} & 0.834 & \multicolumn{1}{c}{---} & 0.774 & 0.695 \\
 & ARI & \textbf{0.968} & \multicolumn{1}{c}{---} & 0.635 & \multicolumn{1}{c}{---} & 0.521 & 0.415 \\
 & Time (s) & \textbf{628.116} & \multicolumn{1}{c}{---} & 2076.538 & \multicolumn{1}{c}{---} & 1184.526 & 1372.447 \\
\bottomrule
\end{tabular}
\end{table}

\subsection{Experiments on Large-Scale Datasets}
\label{subsec:large_scale}

\begin{figure}[!htbp]
  \centering
  \captionsetup[subfigure]{font={scriptsize,bf}, labelfont=bf, skip=1pt}
  \begin{subfigure}[t]{0.235\columnwidth}\centering\includegraphics[width=\linewidth]{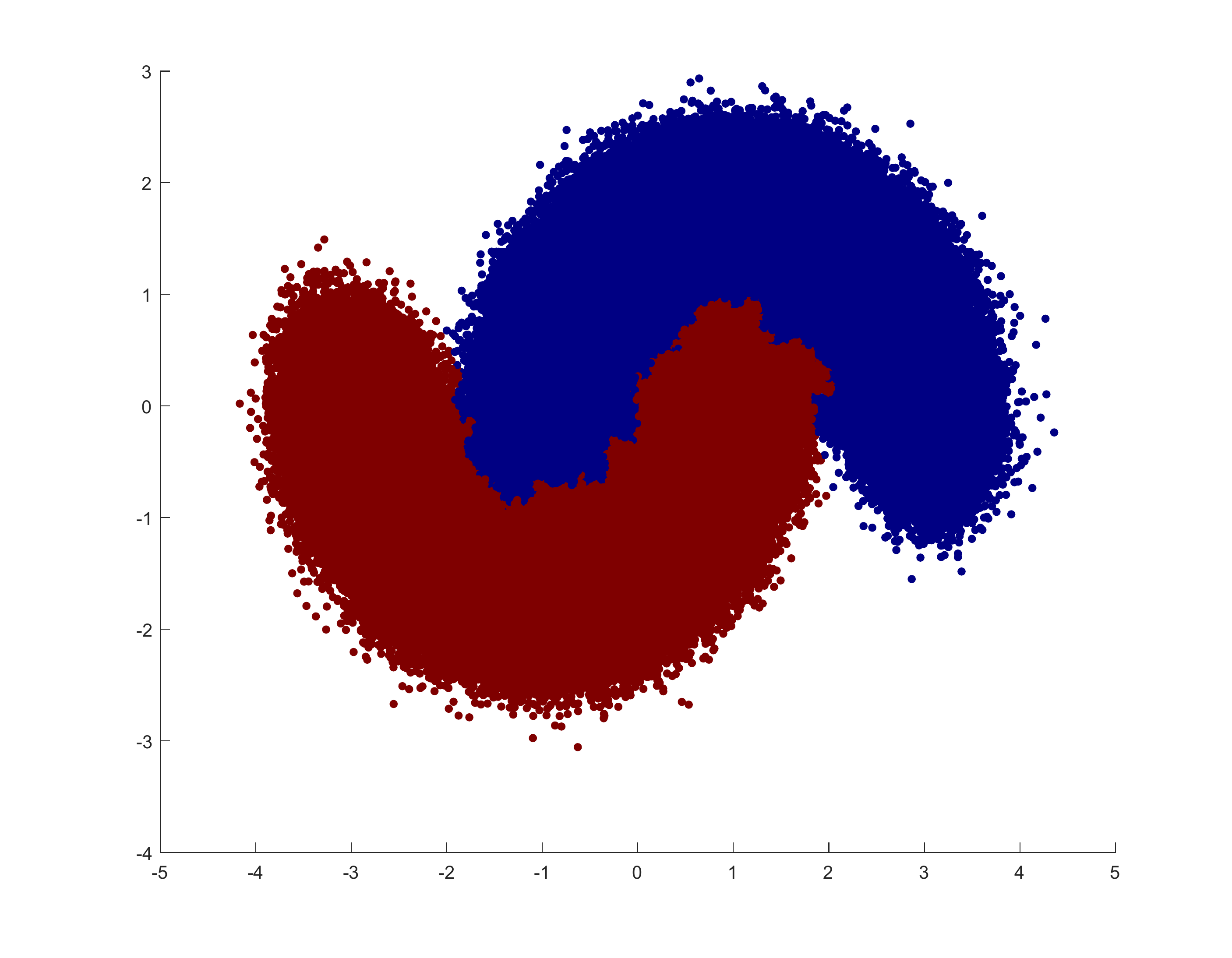}\caption{TB}\end{subfigure}\hfill
  \begin{subfigure}[t]{0.235\columnwidth}\centering\includegraphics[width=\linewidth]{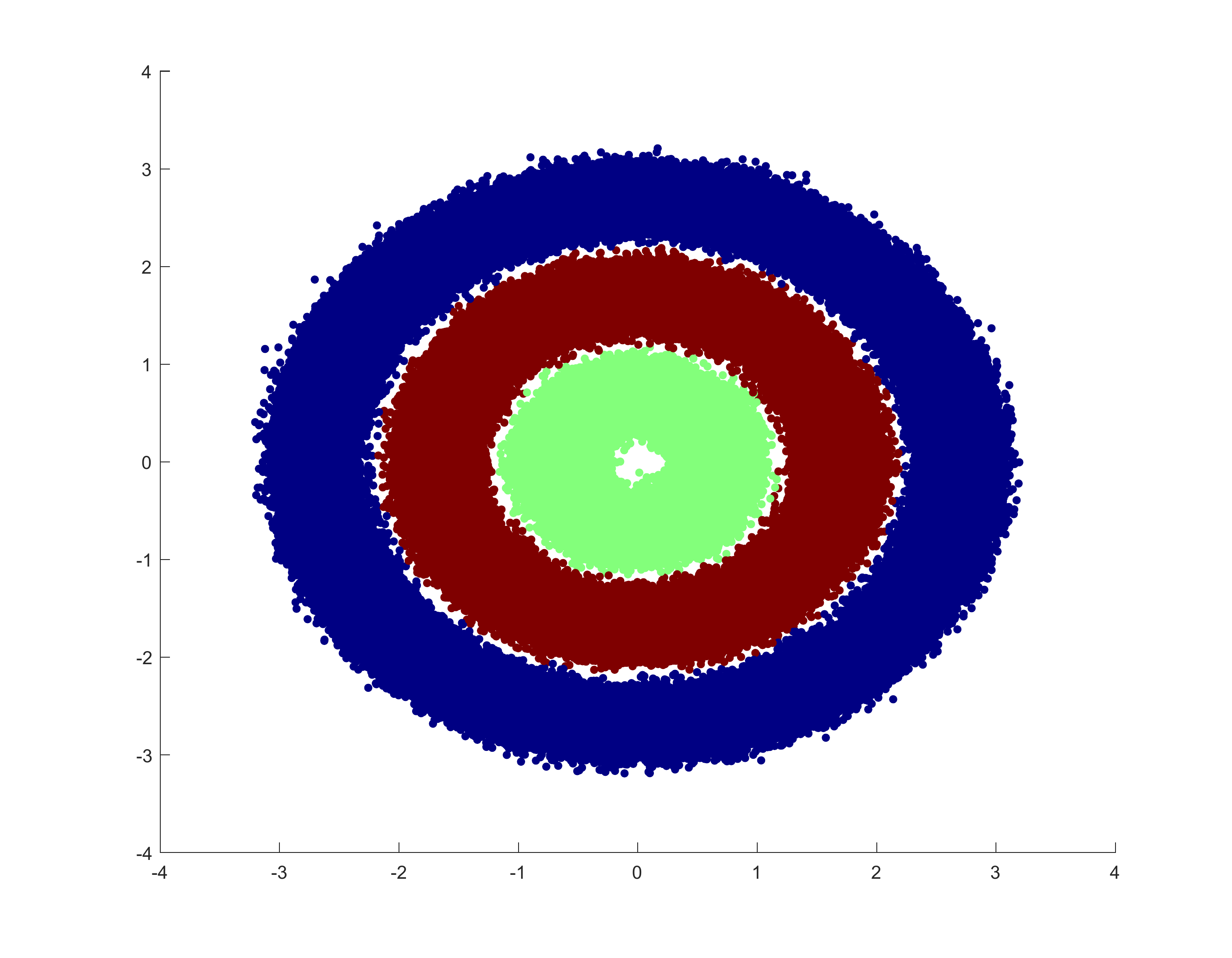}\caption{CC}\end{subfigure}\hfill
  \begin{subfigure}[t]{0.235\columnwidth}\centering\includegraphics[width=\linewidth]{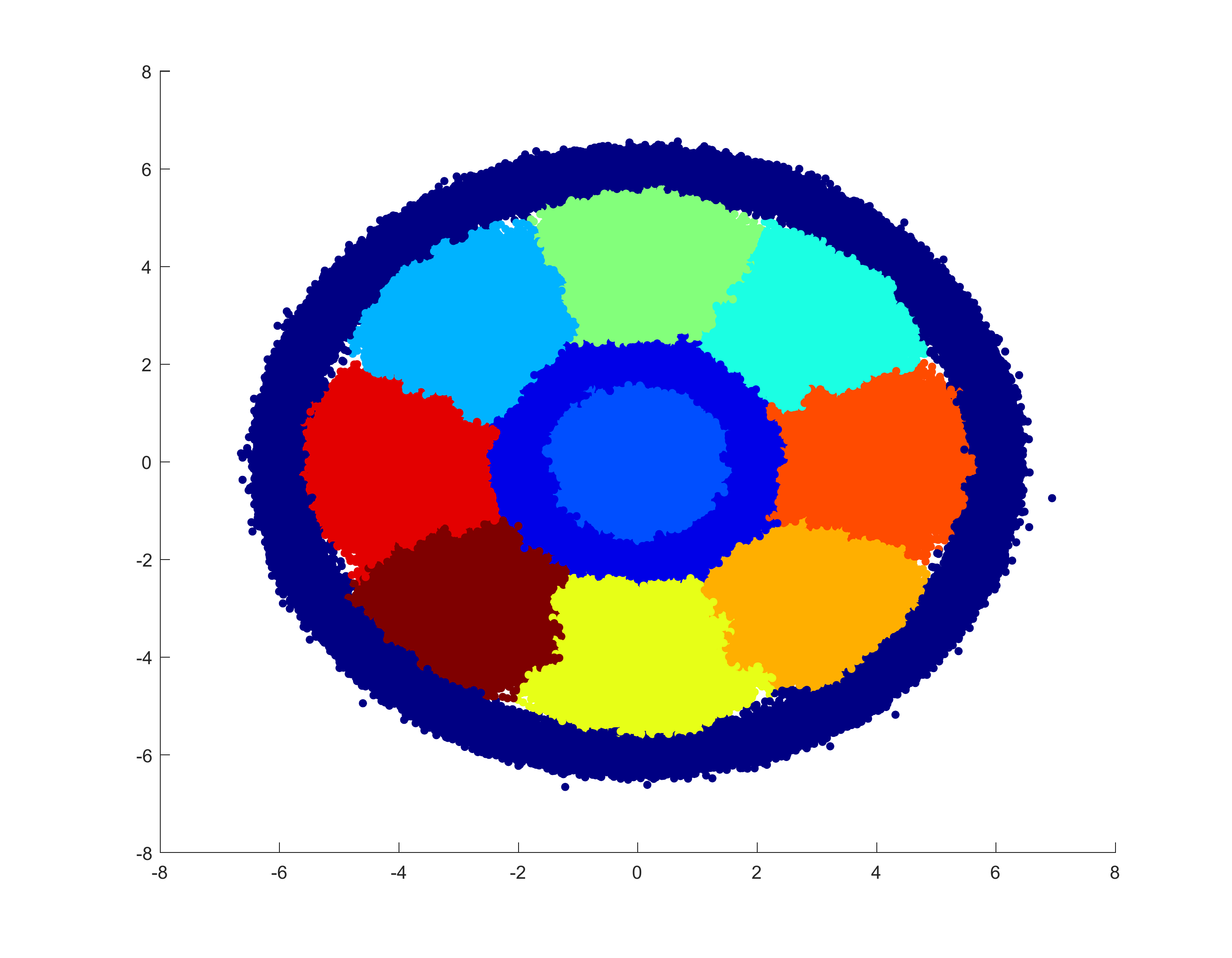}\caption{CG}\end{subfigure}\hfill
  \begin{subfigure}[t]{0.235\columnwidth}\centering\includegraphics[width=\linewidth]{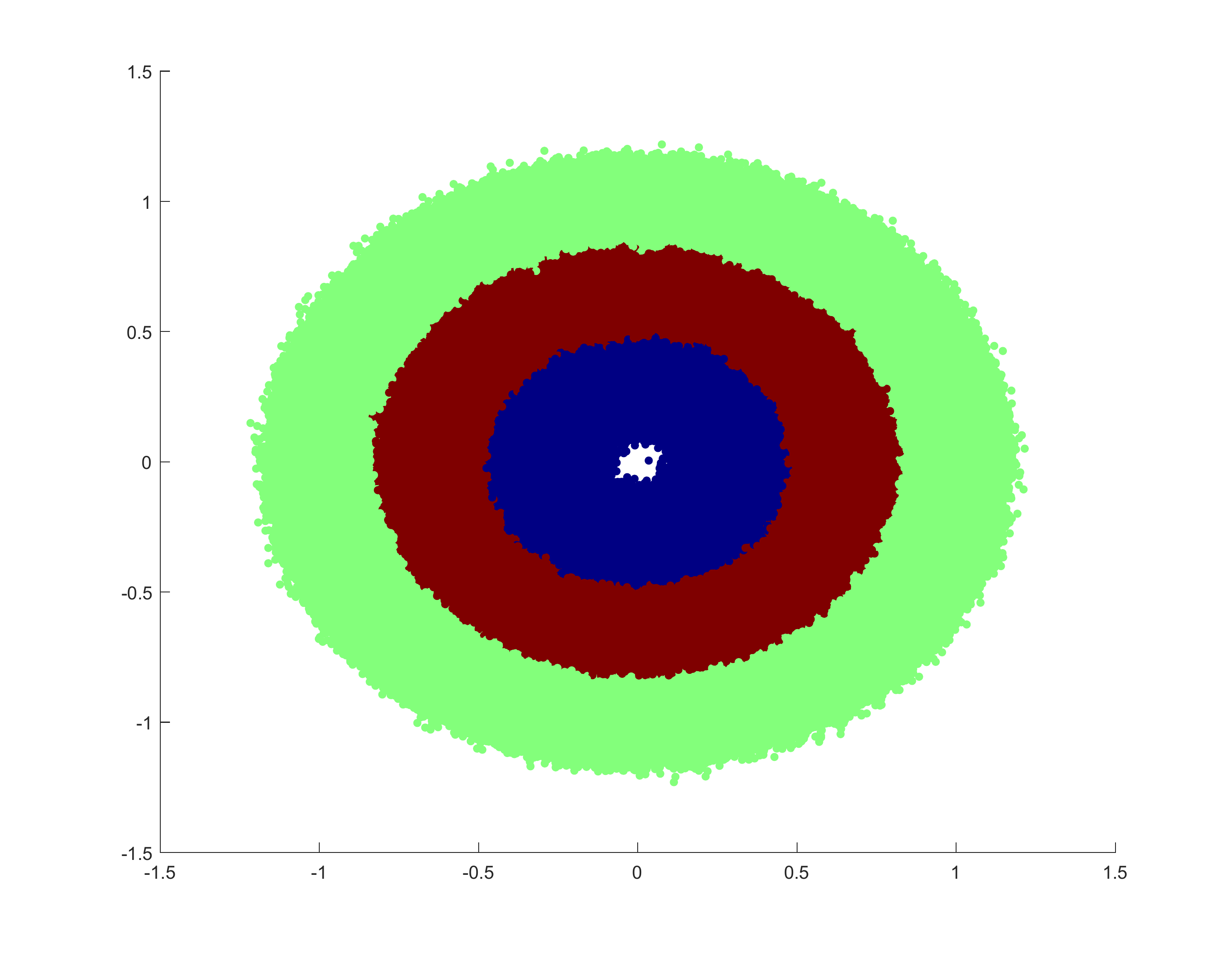}\caption{TC}\end{subfigure}\\[3pt]
  \begin{subfigure}[t]{0.235\columnwidth}\centering\includegraphics[width=\linewidth]{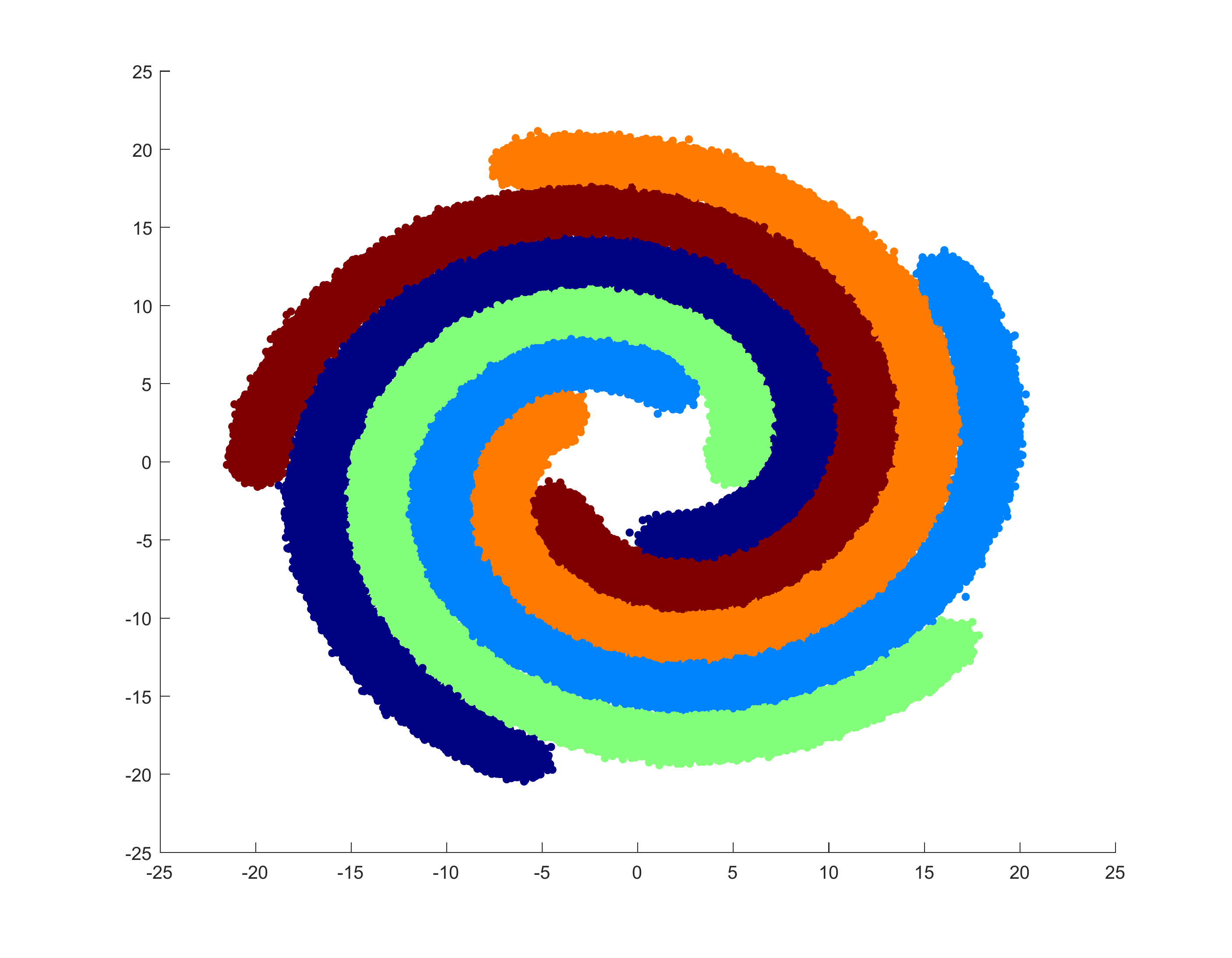}\caption{SL}\end{subfigure}\hfill
  \begin{subfigure}[t]{0.235\columnwidth}\centering\includegraphics[width=\linewidth]{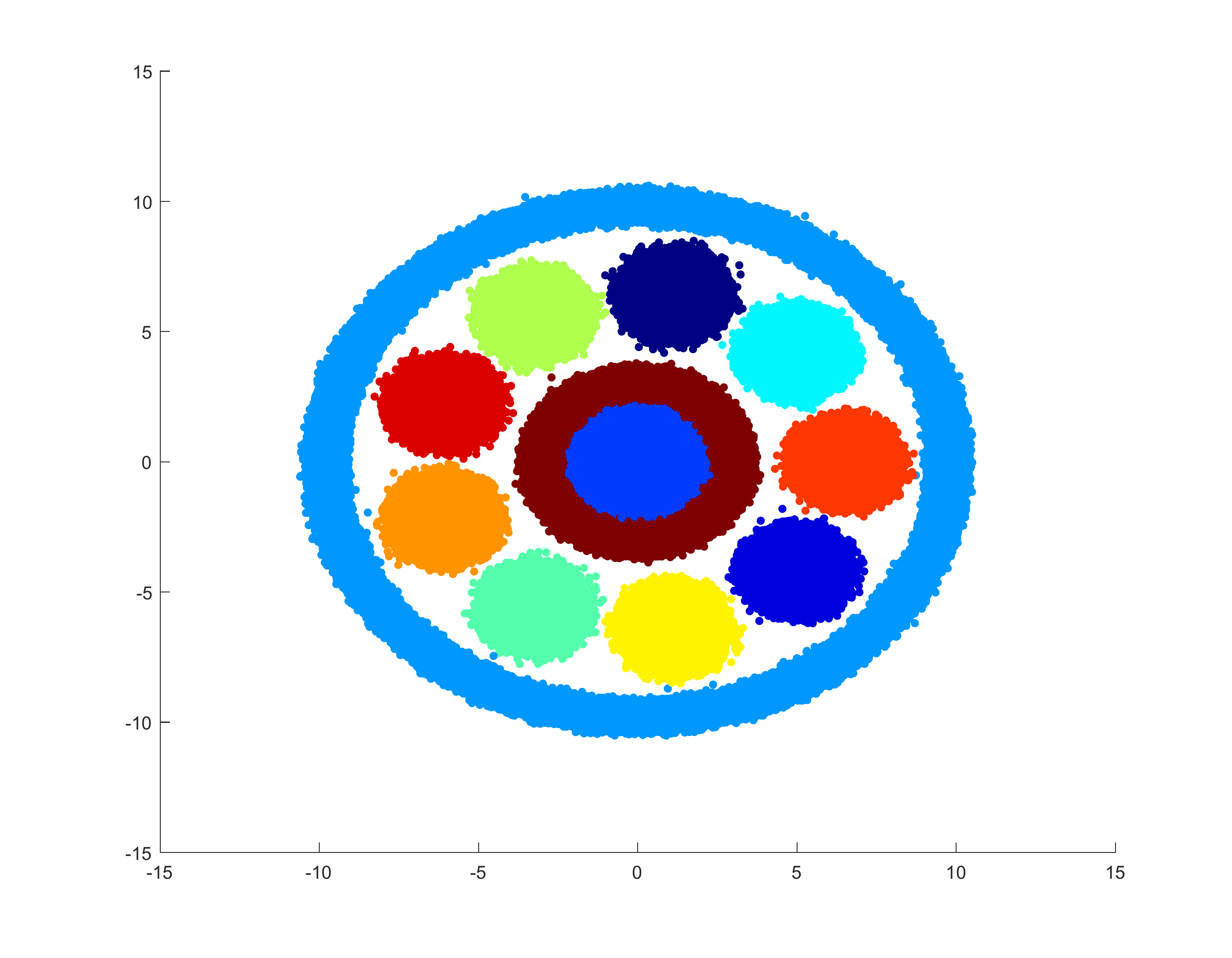}\caption{RN}\end{subfigure}\hfill
  \begin{subfigure}[t]{0.235\columnwidth}\centering\includegraphics[width=\linewidth]{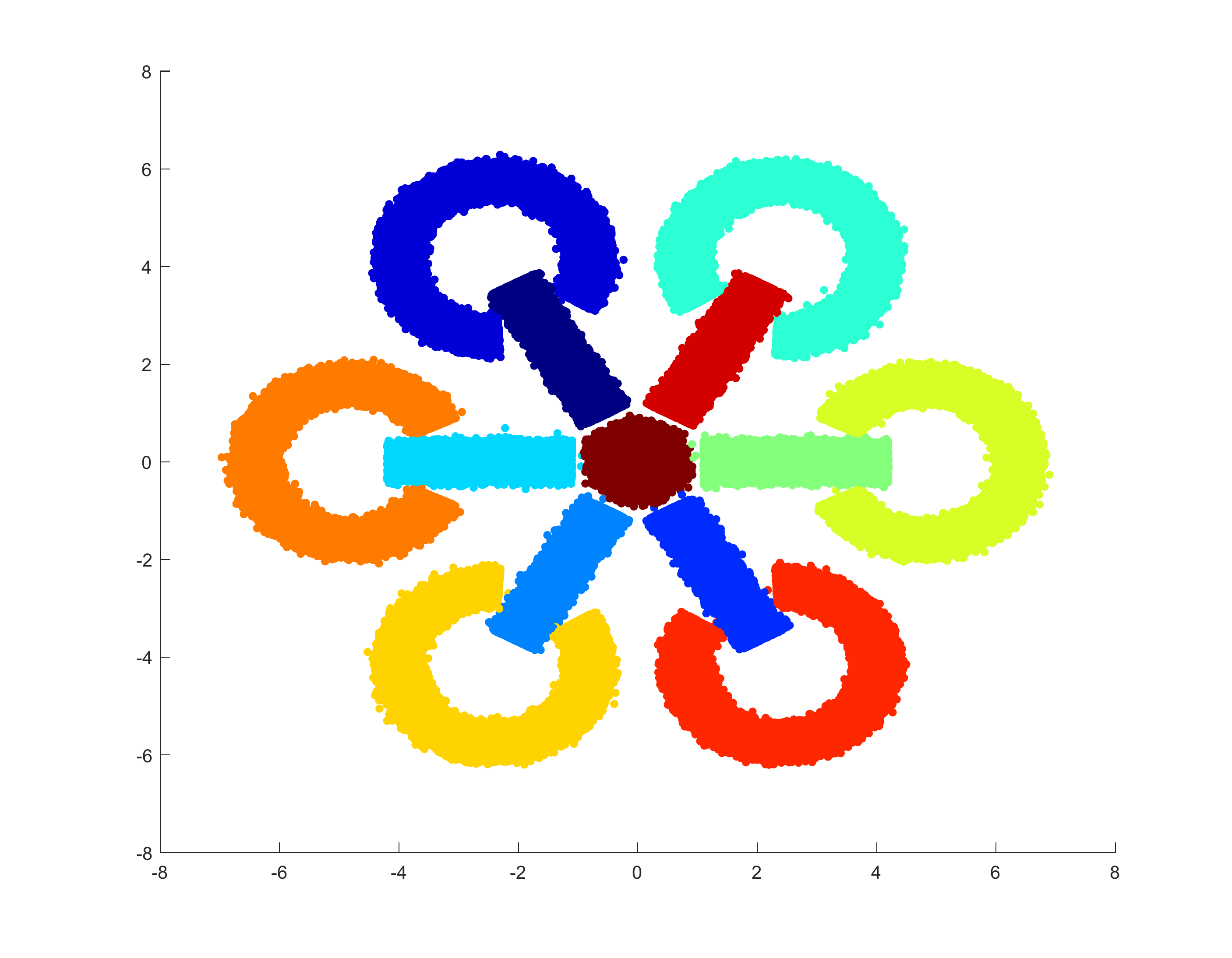}\caption{FL}\end{subfigure}\hfill
  \begin{subfigure}[t]{0.235\columnwidth}\centering\includegraphics[width=\linewidth]{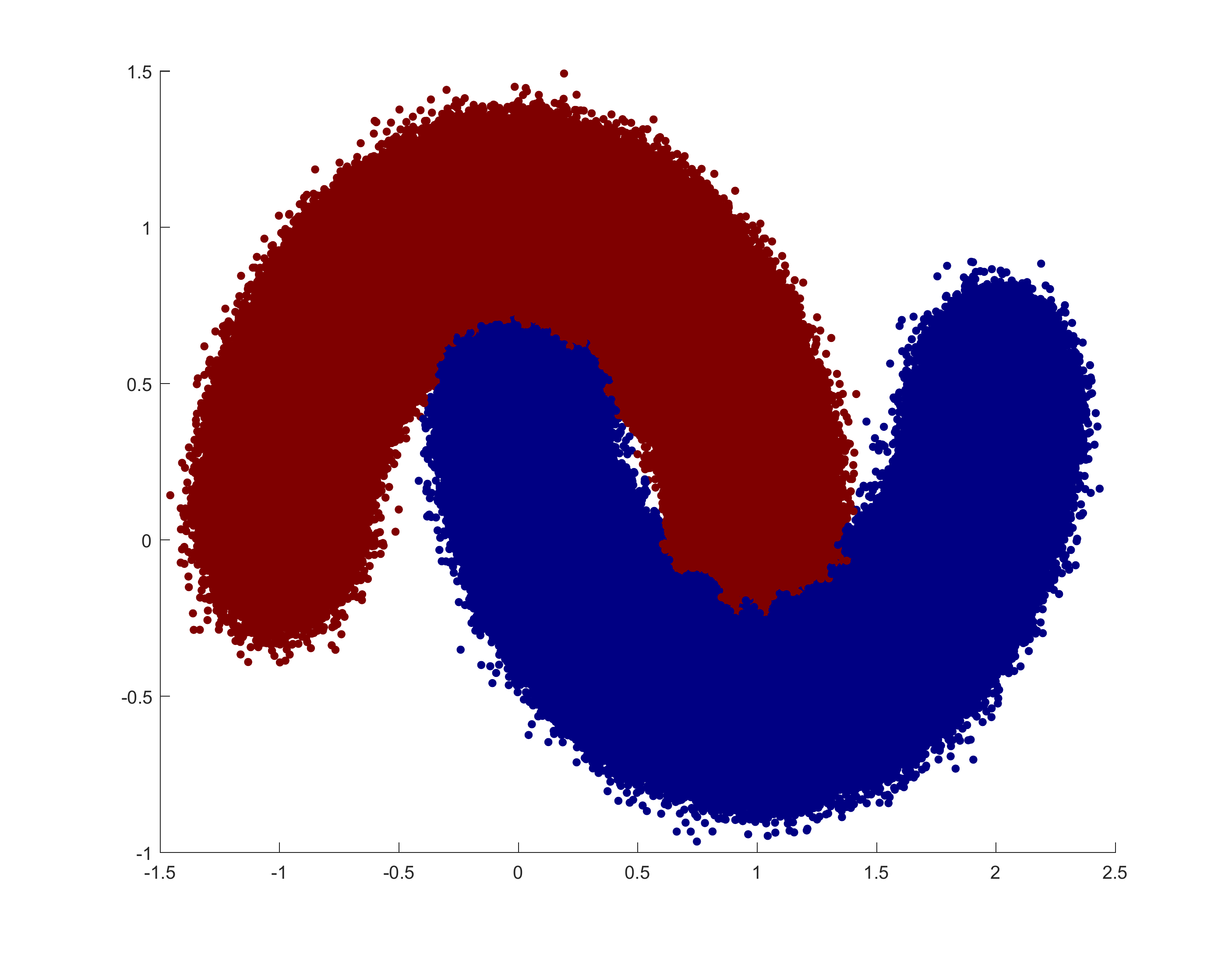}\caption{DM}\end{subfigure}
  \caption{LDP-GB-MST clustering results on eight datasets with approximately $10^6$--$10^7$ samples. Each panel displays the complete dataset; colors distinguish cluster labels within that panel.}
  \label{fig:cluster-large}
\end{figure}

Table~\ref{tab:large_scale} compares LDP-GB-MST with FAST-LDP-MST, GBUSC, USPEC, FSC-PLGB, and GBDP on ten two-dimensional synthetic datasets. These include eight datasets with approximately $10^6$--$10^7$ samples and two datasets with 100 million samples, CC\_100M and CG\_100M. Each method takes the complete dataset as input. The other seven baselines encountered OOM on the eight smaller datasets and were not evaluated on these two datasets.

On the eight datasets with approximately $10^6$--$10^7$ samples, LDP-GB-MST achieves the best or tied-best result on 14 out of 16 NMI/ARI entries. Its scores are close to those of FAST-LDP-MST: on TB, its NMI and ARI are lower by 0.004 and 0.002, while on the other seven datasets it is best or tied for best on both metrics. Larger differences appear in the comparisons with the spectral methods. On CG, its ARI is 0.974, compared with 0.622 for GBUSC, 0.555 for FSC-PLGB, and 0.573 for USPEC. On SL, its NMI reaches 1.000, compared with 0.725, 0.756, and 0.757 for these three methods. Fig.~\ref{fig:cluster-large} shows the clustering results on these eight datasets.

The running time of LDP-GB-MST is around $3$~s on TB, CC, and CG, and $16$--$35$~s on the datasets with approximately $10^7$ samples. It is faster than FAST-LDP-MST on all eight datasets, with the largest speedup of approximately $46\times$ on DM, where their running times are 33.5~s and 1547.6~s. LDP-GB-MST has the shortest time on five of the eight datasets. On TC, its time of 33.4~s is close to the 31.8~s of USPEC and below the 98.0~s of GBDP; FSC-PLGB is faster on RN, and GBUSC is faster on DM.

Both LDP-GB-MST and FAST-LDP-MST extract local density representatives from the original samples. LDP-GB-MST further reduces the graph from $|\mathbf{P}|$ representatives to $M$ granular balls, so edge-weight computation and MSF partitioning operate on fewer nodes. GBUSC and FSC-PLGB instead use ball centers as anchors and apply spectral clustering to a sample--anchor bipartite graph.

On CC\_100M, LDP-GB-MST takes an average of 631.9~s and achieves the highest NMI and ARI of 0.9983 and 0.9995. GBUSC and FSC-PLGB obtain closely comparable scores. GBUSC has the shortest time of 305.8~s, followed by LDP-GB-MST, which is approximately $1.94\times$ faster than FSC-PLGB.

On CG\_100M, LDP-GB-MST achieves the highest NMI of 0.9483 and ARI of 0.9675, with the shortest average time of 628.1~s among the methods that finish. GBUSC, FSC-PLGB, and GBDP obtain ARI of 0.6347, 0.5215, and 0.4148, respectively. LDP-GB-MST is approximately $3.31\times$, $1.89\times$, and $2.19\times$ faster than these three methods. FAST-LDP-MST and USPEC encounter OOM on these two datasets, as indicated by ``---'' in Table~\ref{tab:large_scale}.

\subsection{Experiment on Hyperspectral Image Dataset}
\label{subsec:hyperspectral}

\begin{figure}[!htbp]
  \centering
  \captionsetup[subfigure]{font={tiny,bf}, labelfont=bf, skip=0pt}
  \newcommand{\hypw}{0.13\columnwidth}
  \begin{subfigure}[t]{\hypw}\centering
    \includegraphics[width=\linewidth]{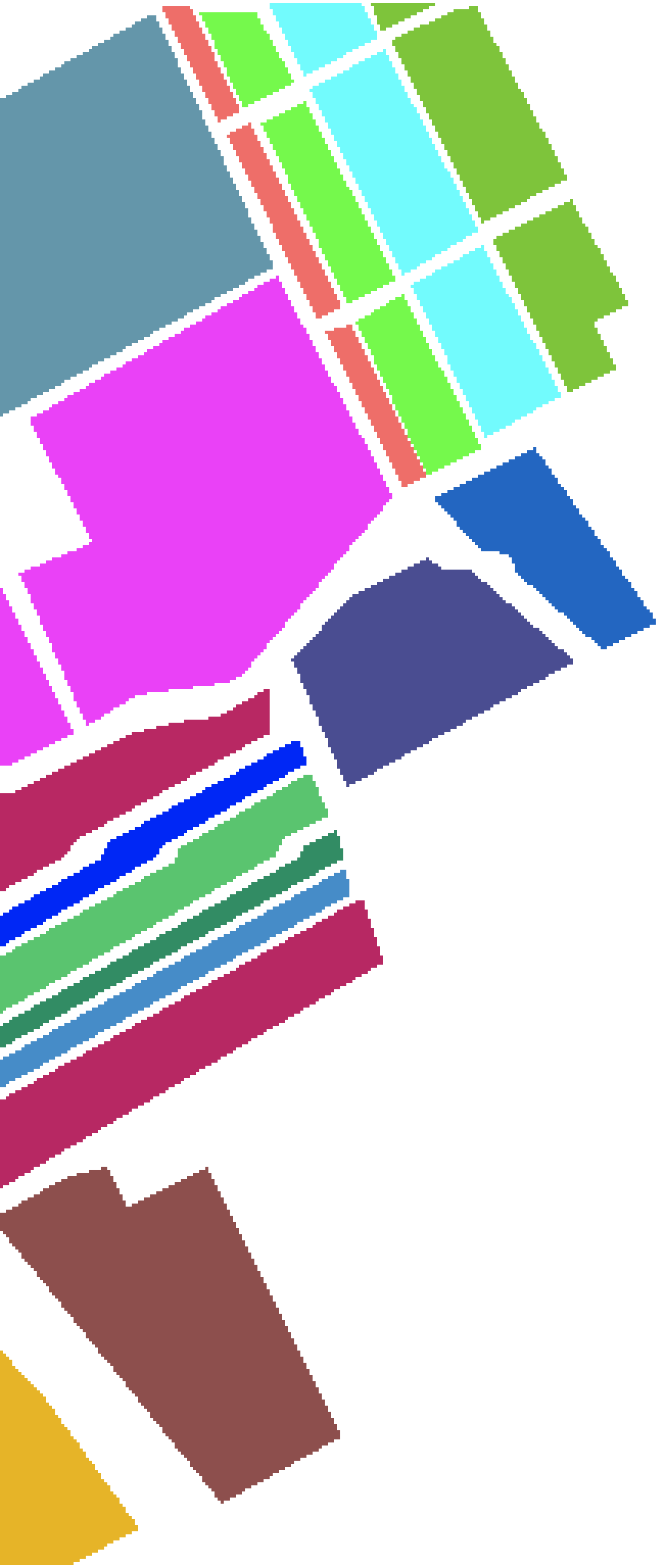}\caption{GT}\end{subfigure}\hfill
  \begin{subfigure}[t]{\hypw}\centering
    \includegraphics[width=\linewidth]{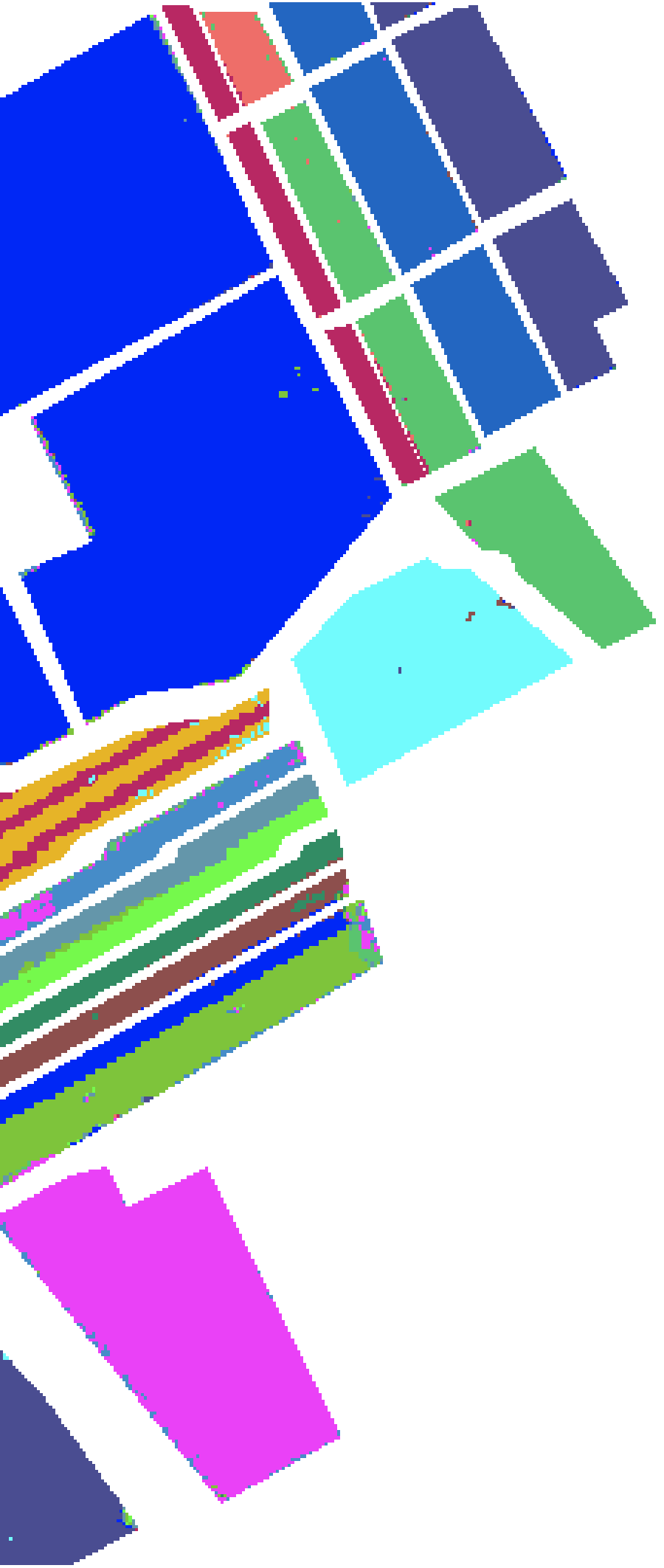}\caption{Ours}\end{subfigure}\hfill
  \begin{subfigure}[t]{\hypw}\centering
    \includegraphics[width=\linewidth]{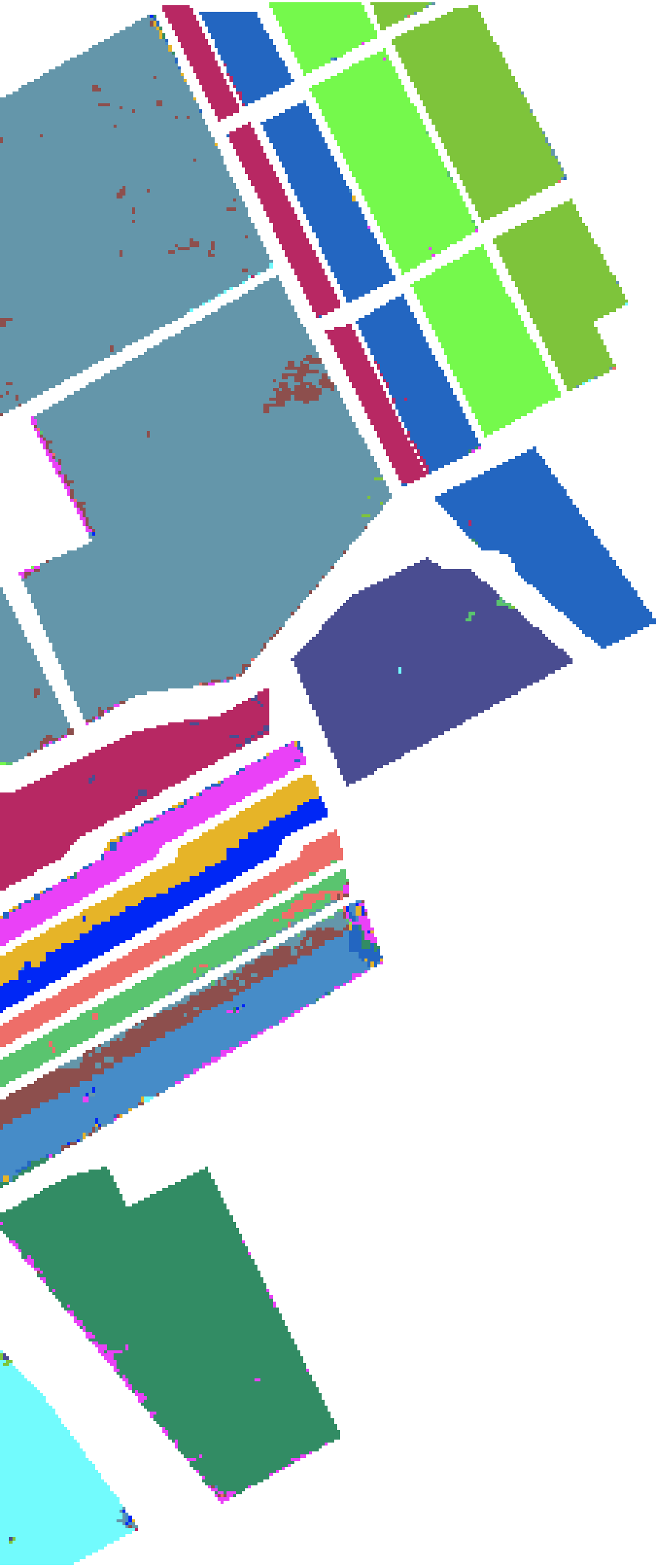}\caption{FAST-LDP-MST}\end{subfigure}\hfill
  \begin{subfigure}[t]{\hypw}\centering
    \includegraphics[width=\linewidth]{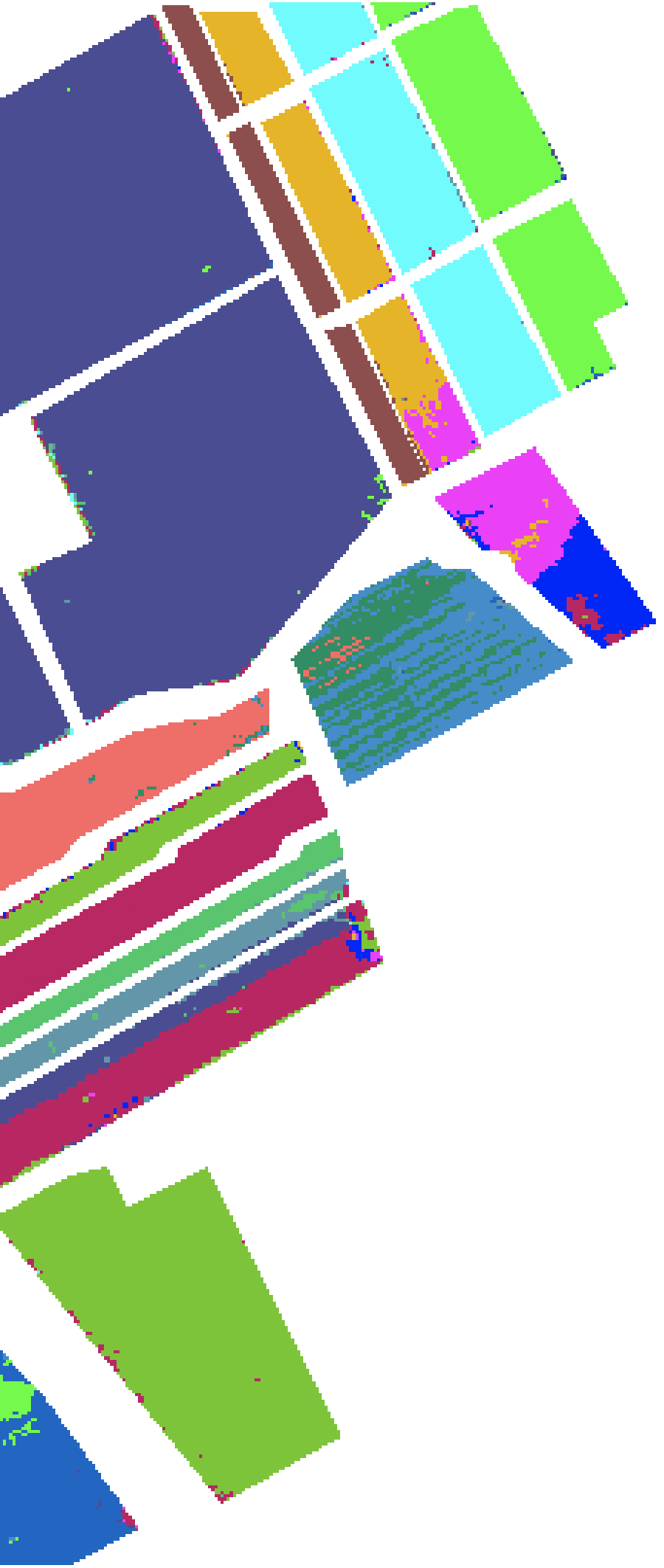}\caption{GBUSC}\end{subfigure}\hfill
  \begin{subfigure}[t]{\hypw}\centering
    \includegraphics[width=\linewidth]{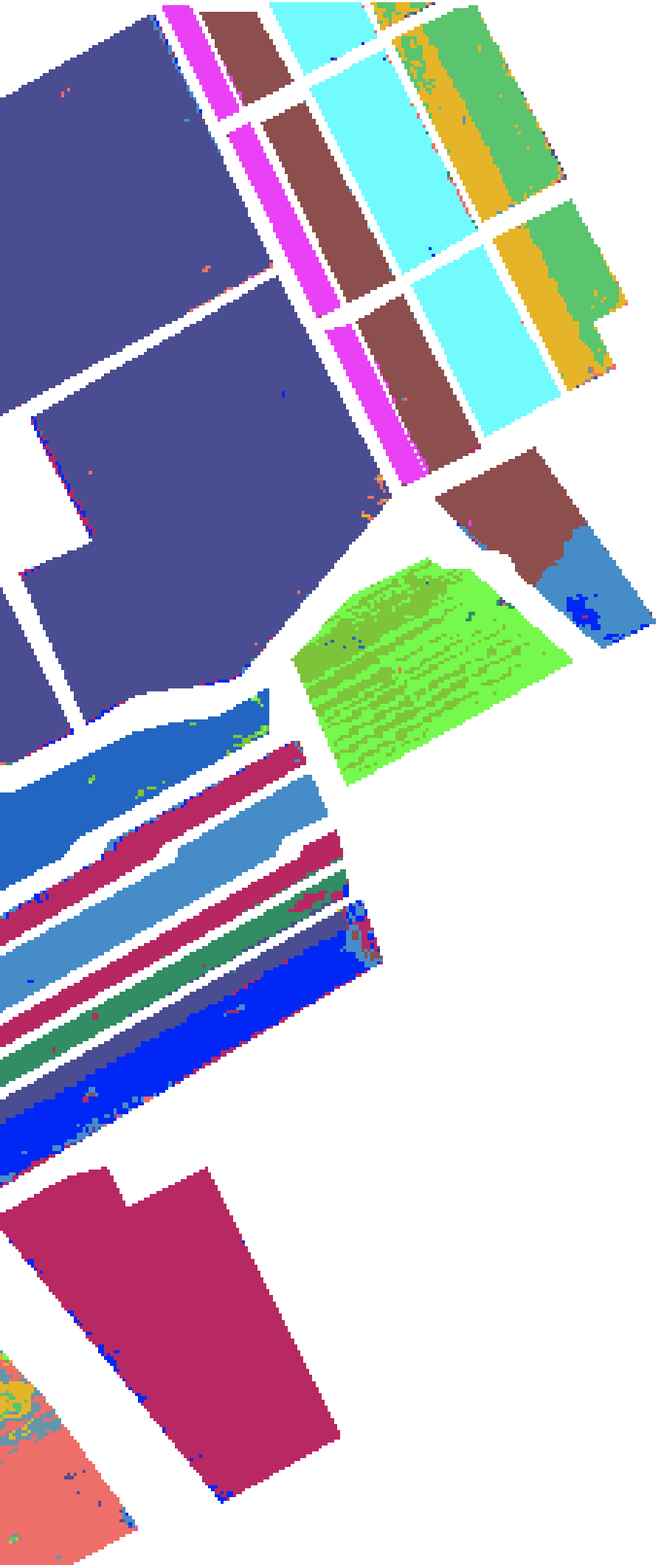}\caption{USPEC}\end{subfigure}\hfill
  \begin{subfigure}[t]{\hypw}\centering
    \includegraphics[width=\linewidth]{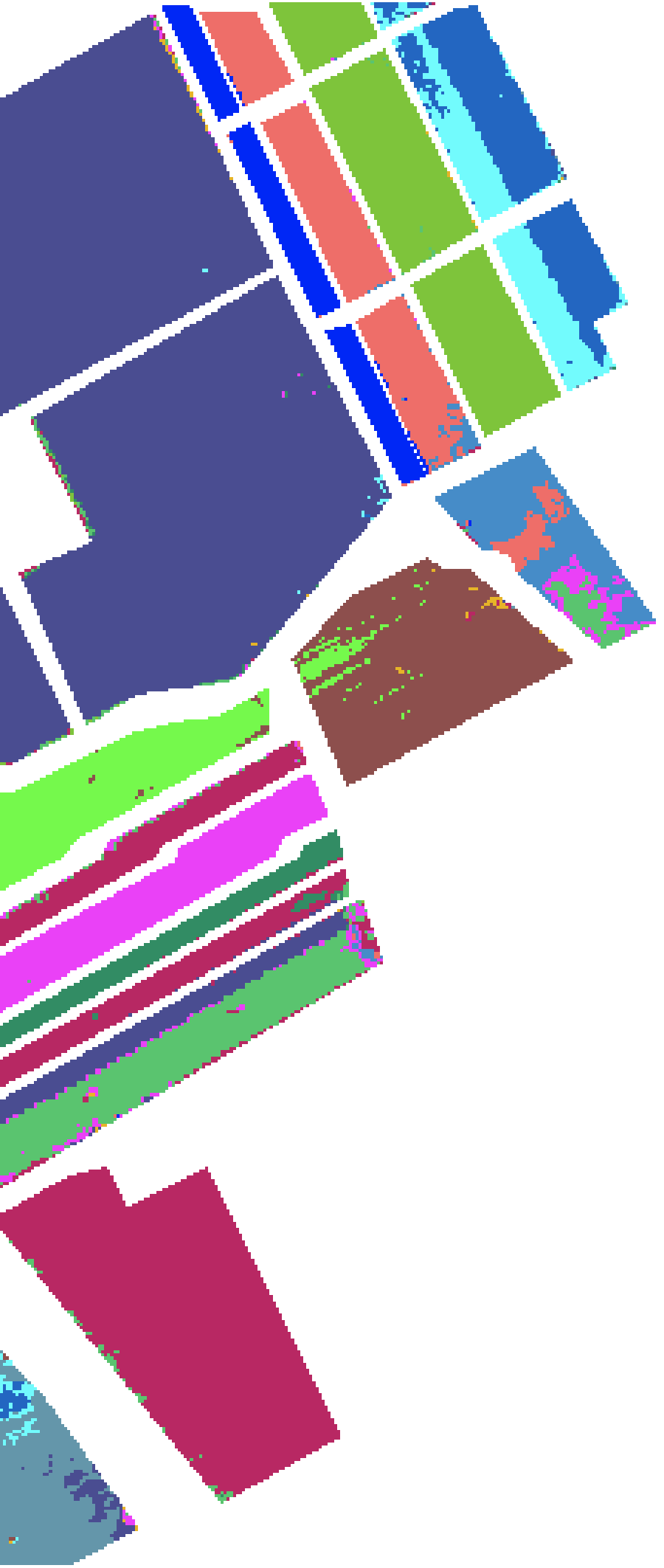}\caption{FSC-PLGB}\end{subfigure}\hfill
  \begin{subfigure}[t]{\hypw}\centering
    \includegraphics[width=\linewidth]{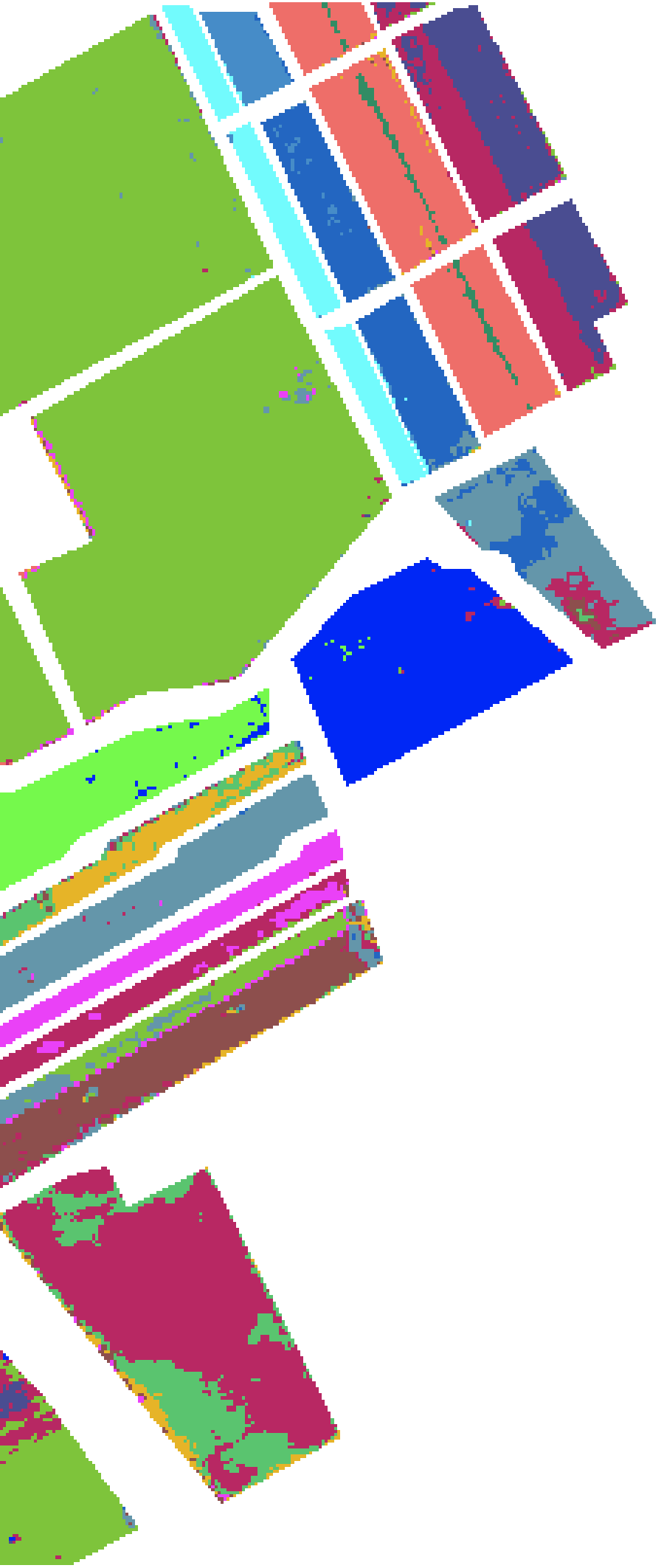}\caption{GBDP}\end{subfigure}\\[1pt]
  \begin{subfigure}[t]{\hypw}\centering
    \includegraphics[width=\linewidth]{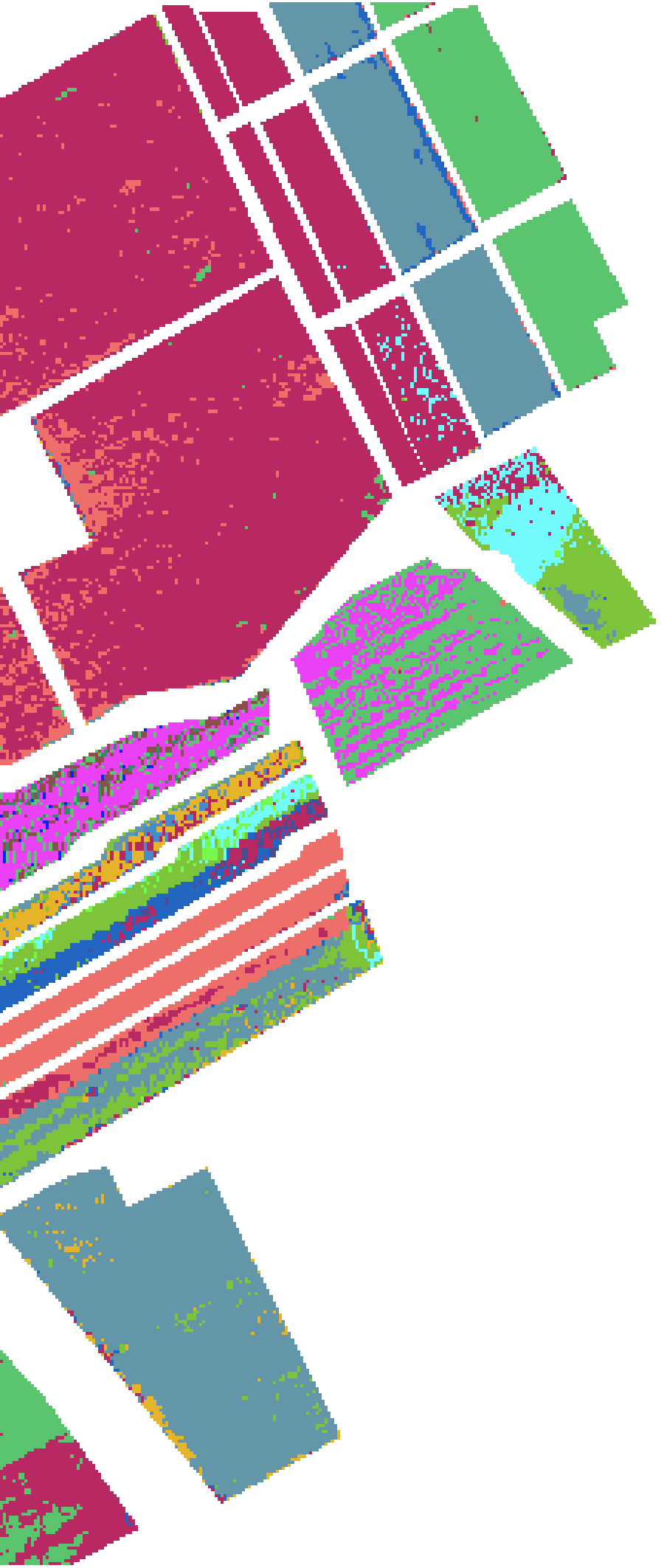}\caption{GBK-DPC}\end{subfigure}\hfill
  \begin{subfigure}[t]{\hypw}\centering
    \includegraphics[width=\linewidth]{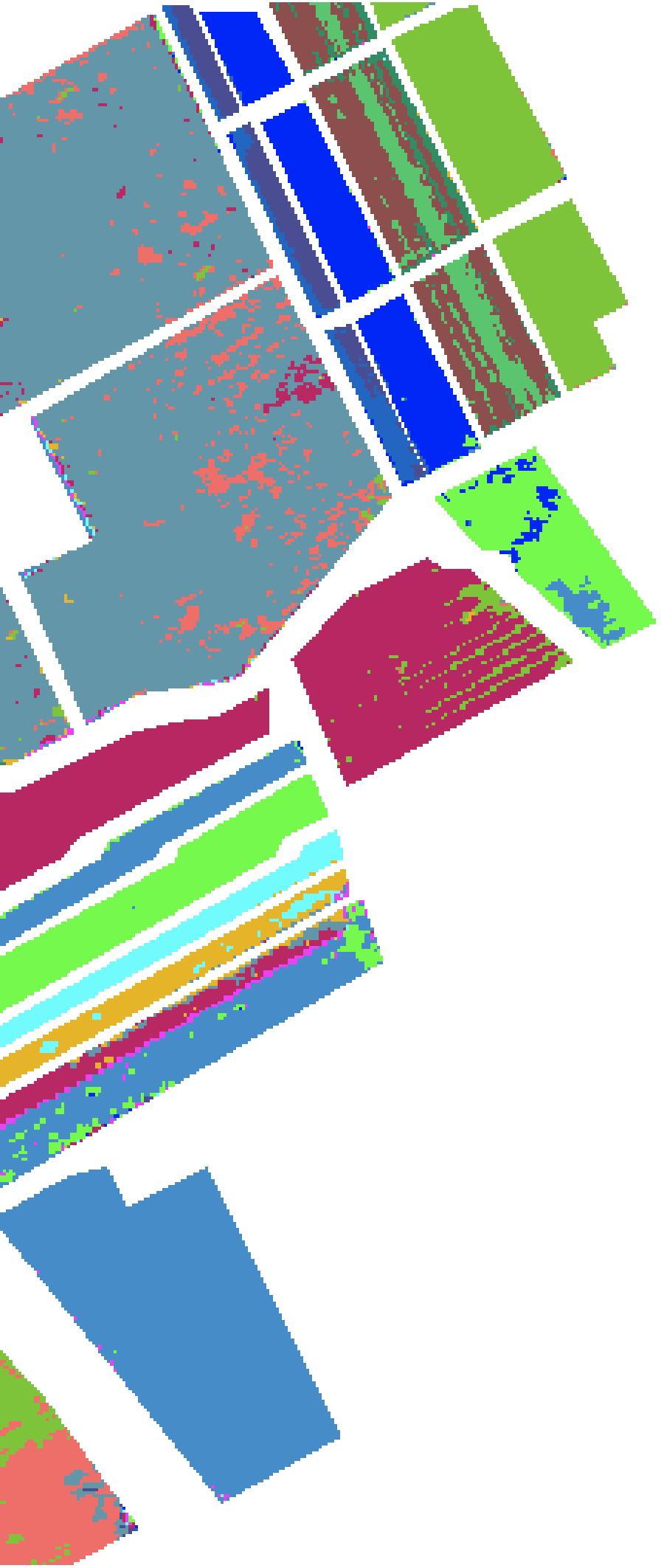}\caption{BlockDPC}\end{subfigure}\hfill
  \begin{subfigure}[t]{\hypw}\centering
    \includegraphics[width=\linewidth]{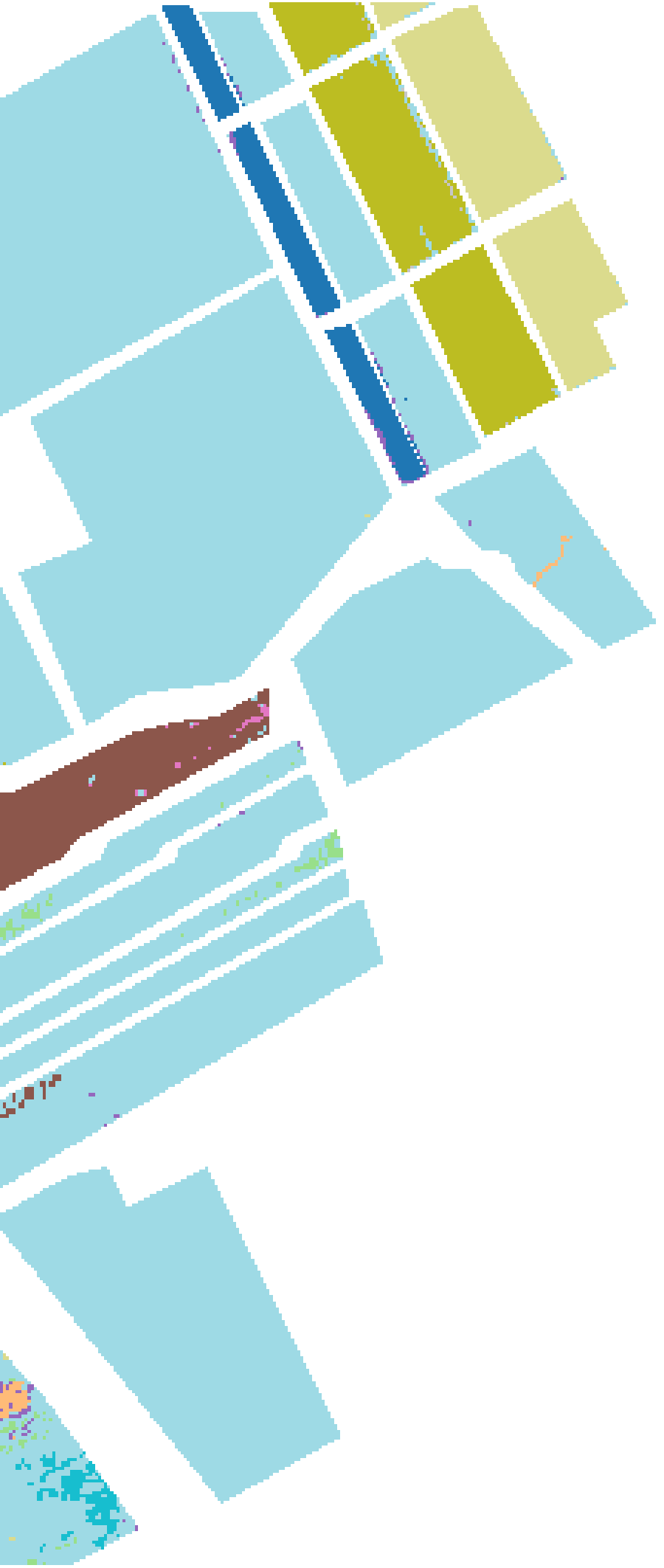}\caption{KS-FDPC}\end{subfigure}\hfill
  \begin{subfigure}[t]{\hypw}\centering
    \includegraphics[width=\linewidth]{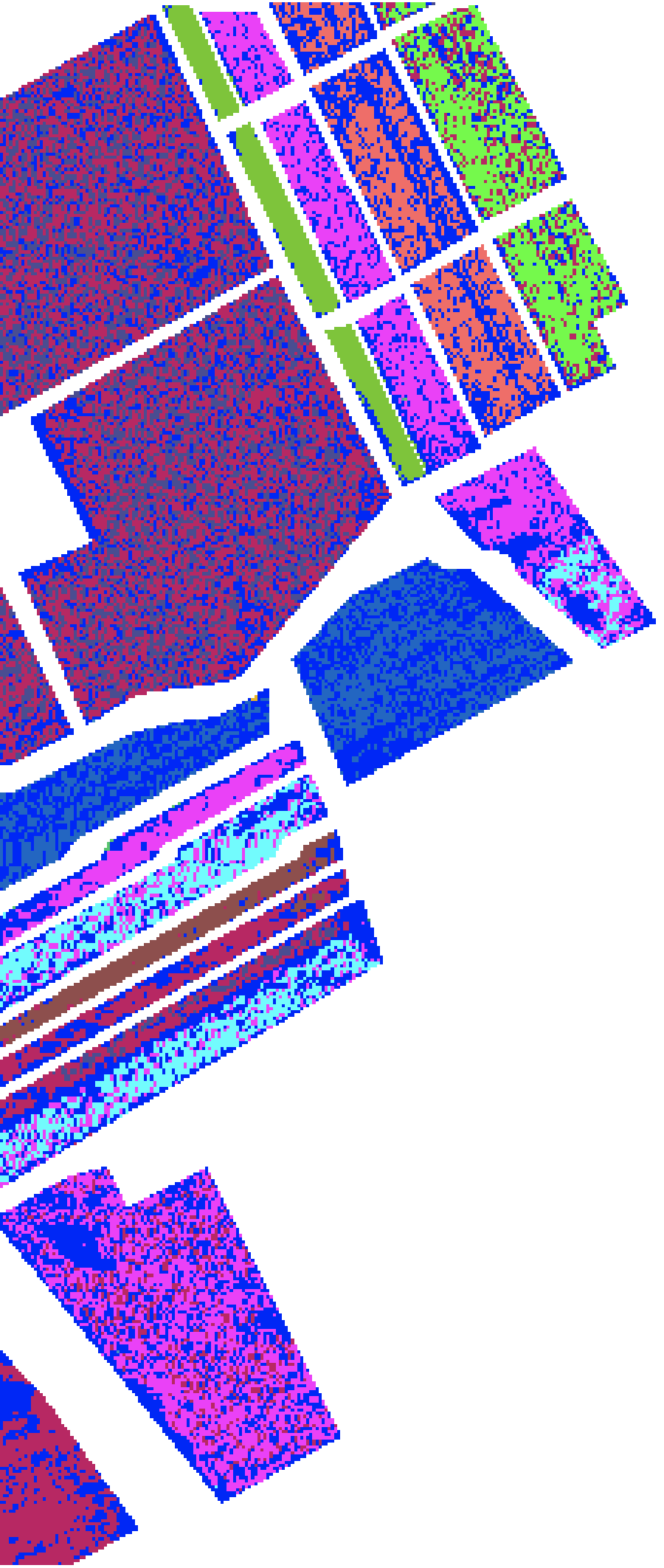}\caption{FDPAN}\end{subfigure}\hfill
  \begin{subfigure}[t]{\hypw}\centering
    \includegraphics[width=\linewidth]{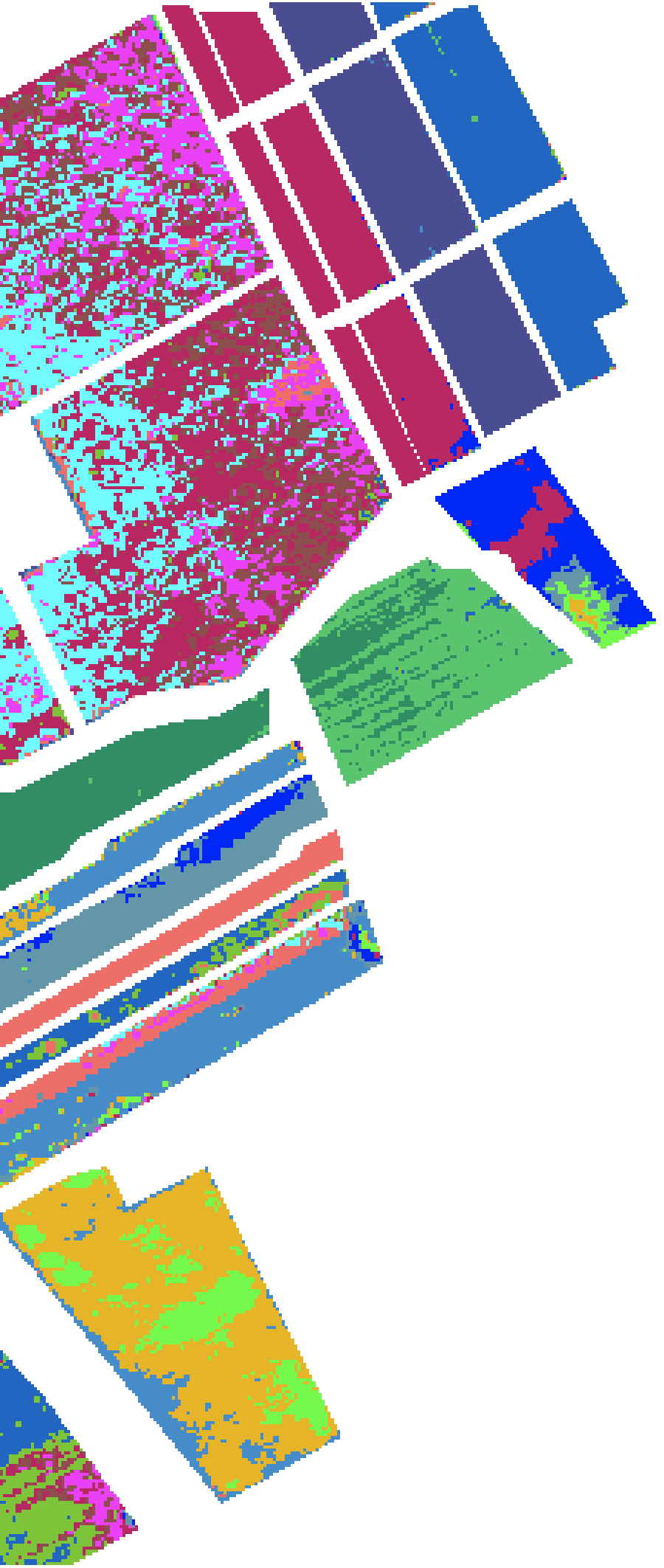}\caption{FSSC}\end{subfigure}\hfill
  \begin{subfigure}[t]{\hypw}\centering
    \includegraphics[width=\linewidth]{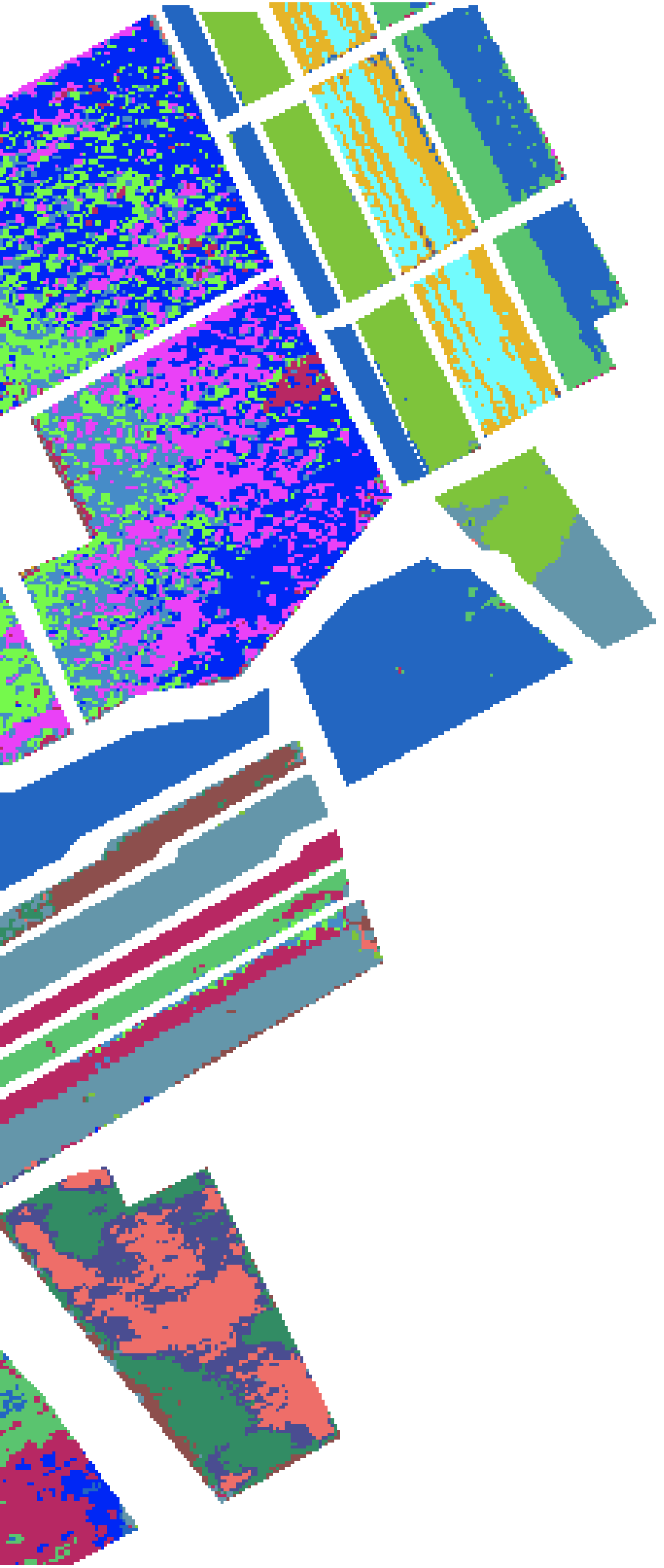}\caption{FDBC}\end{subfigure}\hfill
  \hspace*{\hypw}
  \caption{Spatial clustering maps on the Salinas dataset. (a) Ground truth. (b)--(m) Results of LDP-GB-MST and 11 comparison methods. Colors are independently assigned within each map to distinguish cluster labels. GBSC does not obtain a valid clustering result on Salinas and is omitted.}
  \label{fig:hyperspectral-visualization}
\end{figure}

Salinas is a hyperspectral remote sensing dataset in which surface materials of the same class typically form spatially contiguous regions. Beyond the spectral features, the spatial connectivity of regions and the consistency of their boundaries can be used to compare partitions produced by different methods. Salinas contains $54{,}129$ samples, $204$ bands, and $16$ ground-cover classes. Fig.~\ref{fig:hyperspectral-visualization} shows the spatial clustering maps of each method on the full Salinas dataset.

Table~\ref{tab:nmiari} shows that LDP-GB-MST reached the highest ARI on Salinas at $0.701$, above the $0.662$, $0.660$, and $0.658$ of GBUSC, USPEC, and FSC-PLGB. Its NMI was $0.836$, $0.012$ below the maximum of $0.848$. Table~\ref{tab:time} shows that the running time of LDP-GB-MST on this dataset was $4.4$~s---not the shortest, but still on the order of seconds.

In Fig.~\ref{fig:hyperspectral-visualization} the colors of each method are only used to distinguish cluster labels within its own map; the same color across maps does not indicate the same class. LDP-GB-MST preserved relatively complete spatial connectivity in the main regions and produced clear boundaries between the central band region and several adjacent regions. FAST-LDP-MST, GBUSC, USPEC, and FSC-PLGB recovered the overall shape of the main regions but still mixed pixels near some boundaries and small regions. FDPAN, FSSC, and FDBC produced maps with more fragmented regions or merged neighboring regions. GBSC did not produce a valid clustering on Salinas and is therefore omitted from the figure.



\subsection{Parameter Sensitivity Analysis}
\label{subsec:sensitivity}

\begin{figure}[!htbp]
  \centering
  \captionsetup[subfigure]{font={small,bf}, labelfont=bf, skip=2pt}
  \begin{subfigure}[t]{\columnwidth}\centering
    \includegraphics[width=0.88\linewidth]{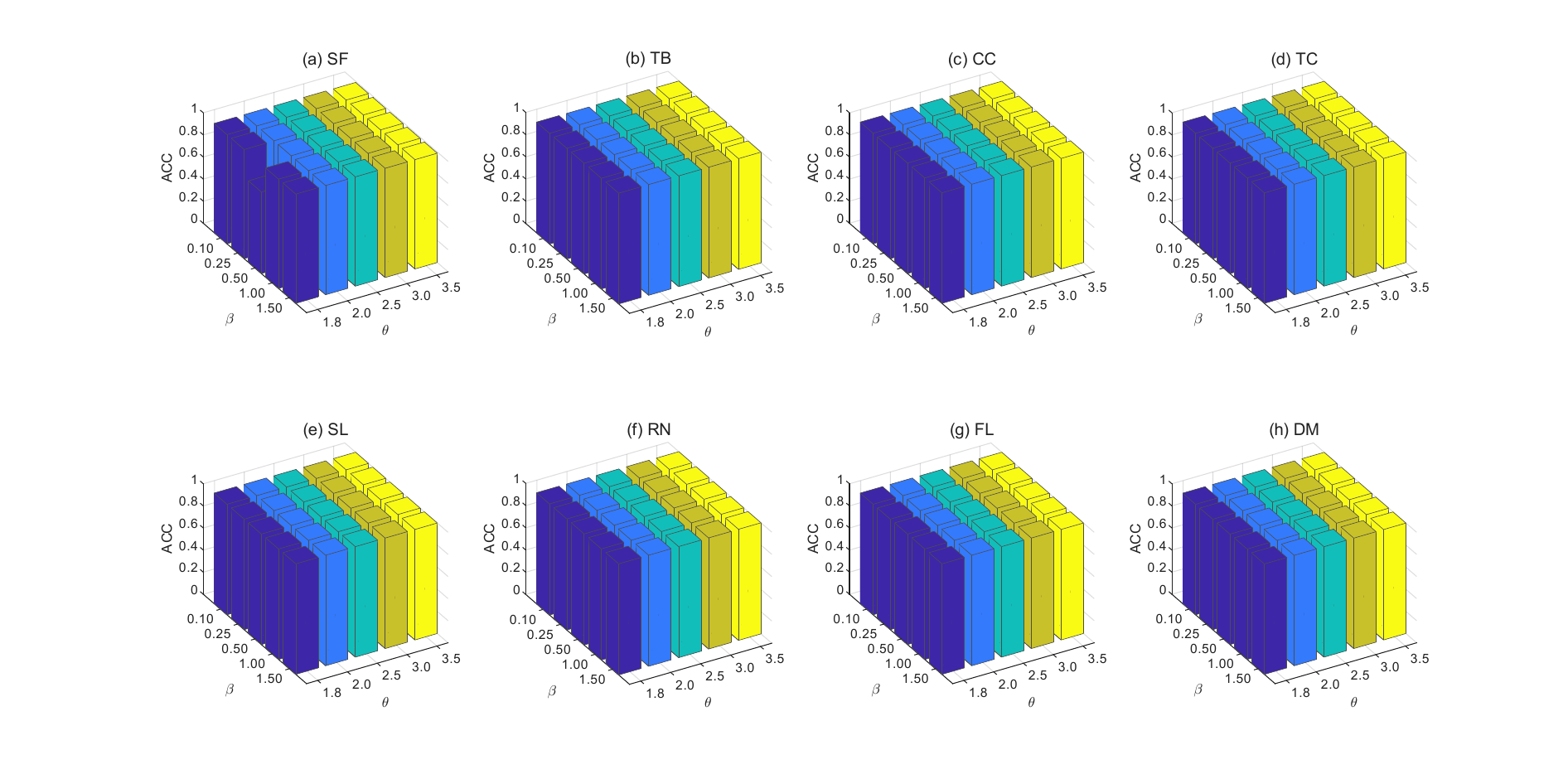}
    \caption{ACC across $(\beta, \theta)$}
  \end{subfigure}\par\smallskip
  \begin{subfigure}[t]{\columnwidth}\centering
    \includegraphics[width=0.88\linewidth]{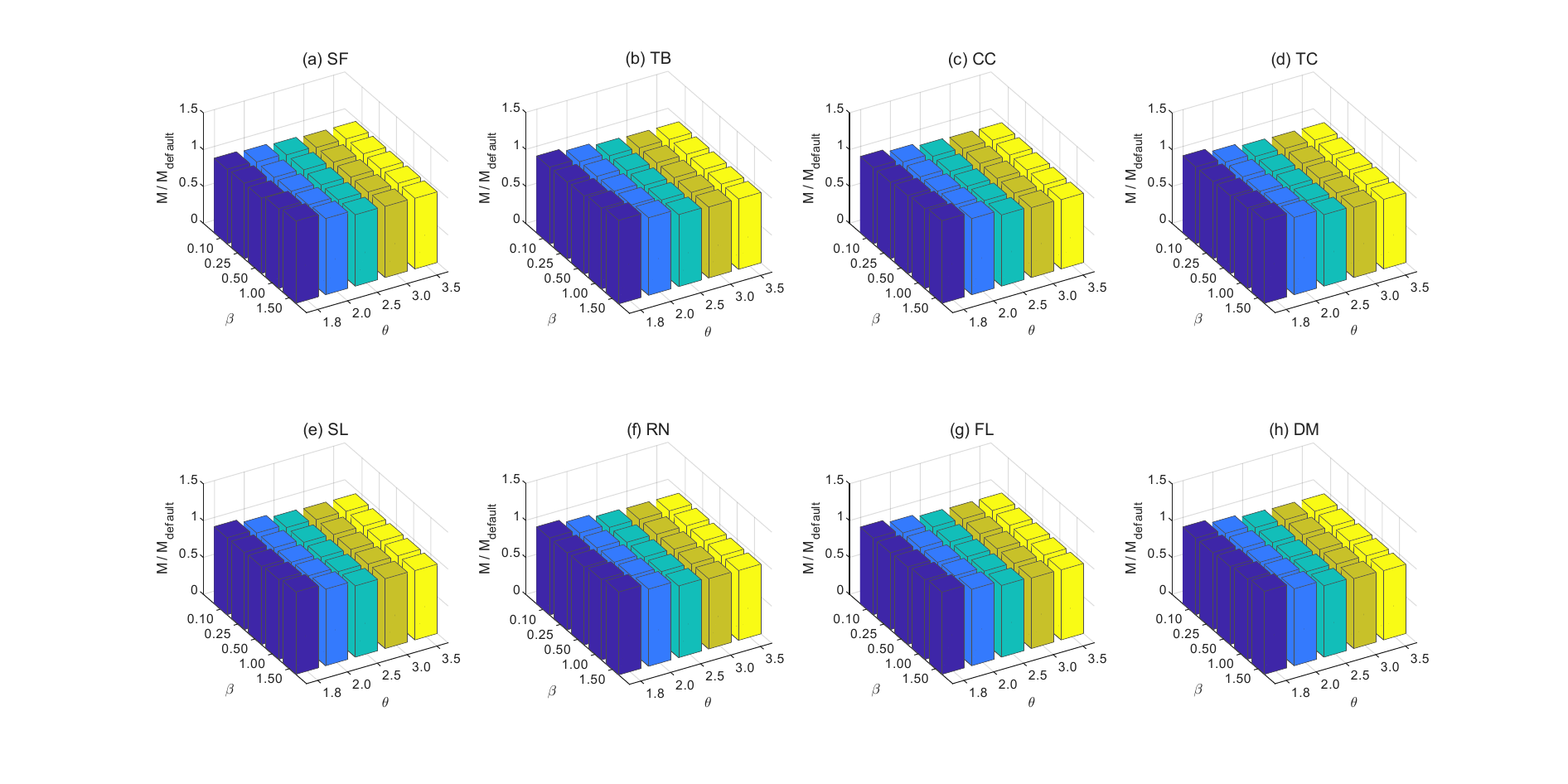}
    \caption{Number of granular balls $M$ across $(\beta, \theta)$}
  \end{subfigure}
  \caption{Parameter sensitivity of LDP-GB-MST on the medium-scale SF and 7 large-scale datasets with $N\!\geq\!10^6$, with $\beta\!\in\!\{0.1,0.25,0.5,1.0,1.5\}$ and $\theta\!\in\!\{1.8,2.0,2.5,3.0,3.5\}$. (a) On the large-scale datasets the ACC surface is nearly flat and $\geq\!0.996$. (b) $M$ fluctuates within about $1.5\times$ while ACC is almost unchanged.}
  \label{fig:sensitivity-combined}
\end{figure}

We examined the effect of the density-tuning parameter $\beta$ and the granular ball expansion threshold $\theta$. The parameter sweep covered the medium-scale dataset SF and seven large-scale datasets TB, CC, TC, SL, RN, FL, and DM, with the size threshold ratio fixed at $\tau=0.018$. We took $\beta \in \{0.1,0.25,0.5,1.0,1.5\}$ and $\theta \in \{1.8,2.0,2.5,3.0,3.5\}$, yielding $25$ parameter combinations per dataset and $200$ dataset--parameter combinations in total. Parameter sensitivity was measured by clustering accuracy (ACC, the fraction of samples whose cluster labels match the ground truth under the optimal label permutation); the default-parameter NMI and ARI comparisons are given in Table~\ref{tab:nmiari} for SF and Table~\ref{tab:large_scale} for the seven large-scale datasets. Fig.~\ref{fig:sensitivity-combined} shows ACC and granular ball counts, with the latter normalized to the value at $(\beta,\theta)=(0.5,2.0)$.

As shown in Fig.~\ref{fig:sensitivity-combined}(a), the ACC on TB, CC, TC, SL, RN, FL, and DM varied little with $\beta$ and $\theta$: the range (max minus min) over the $25$ parameter combinations did not exceed $10^{-3}$ on any of these datasets, and all values stayed above $0.996$. Fig.~\ref{fig:sensitivity-combined}(b) shows that the number of granular balls fluctuated within about $1.5\times$ under $(\beta,\theta)$; on RN, for example, the ball count moved from $20{,}910$ to $24{,}925$ while the range of ACC remained within $10^{-3}$.

Out of the $200$ parameter combinations across the 8 datasets, $175$ produced ACC $>99\%$, all on the seven large-scale datasets. On SF, ACC ranged from $0.738$ to $0.989$, with the lowest value occurring at $(\beta,\theta)=(0.5,1.8)$. $\beta$ and $\theta$ were stable on the large-scale datasets considered here.


\subsection{Ablation Study on Edge Weight Design}
\label{subsec:ablation}

We conducted an ablation study to test whether the relative geometric distance factor $D$ and the density factor $1/\rho$ in the edge weight $W = D/\rho$ are both necessary, and under which situations each factor dominates. Keeping the other steps of Section~\ref{subsec:gb_gen} and Section~\ref{subsec:graph} unchanged, we built two variants: removing the density factor gives $W = D$, and removing the relative geometric distance factor gives $W = 1/\rho$. From the datasets in Section~\ref{subsec:setup}, we selected five representative datasets with $N<10^8$, CG, SF, MNIST, AGG, and Flame, covering different density and geometric properties.

\begin{figure}[!htbp]
  \centering
  \includegraphics[width=\columnwidth]{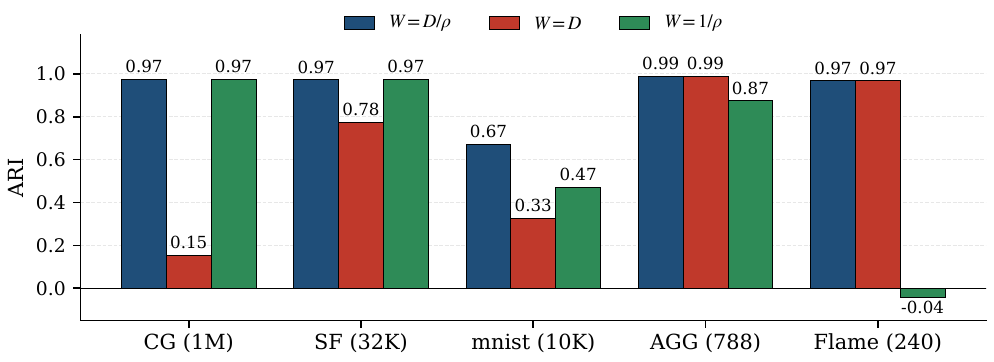}
  \caption{Edge-weight ablation, measured by ARI. The three variants are the full edge weight $W = D/\rho$, relative geometric distance only $W = D$, and density factor only $W = 1/\rho$. The full-version values match the LDP-GB-MST ARI entries in Table~\ref{tab:nmiari} for SF, MNIST, AGG, and Flame, and in Table~\ref{tab:large_scale} for CG.}
  \label{fig:ablation-edgeweight}
\end{figure}

The measured results, reported in ARI, are shown in Fig.~\ref{fig:ablation-edgeweight}. On the density-heterogeneous CG and SF, removing the density factor dropped ARI on CG from $0.974$ to $0.153$ and on SF from $0.973$ to $0.775$, whereas removing the relative geometric distance factor had almost no effect. MNIST was affected by both factors: removing the density factor lowered ARI from $0.670$ to $0.325$, and removing the relative geometric distance factor lowered it from $0.670$ to $0.471$. The opposite pattern was observed on the small datasets AGG and Flame. On these datasets, incorporating geometric distance improves the partition obtained with shared-neighborhood density alone. Removing the relative geometric distance factor dropped ARI on Flame from $0.967$ to $-0.042$ and on AGG from $0.990$ to $0.874$. Each factor was decisive on a different dataset group, and the full edge weight gave the highest ARI on all 5 datasets.


\subsection{Robustness Analysis}
\label{subsec:robustness}

To systematically evaluate the robustness of the LDP-GB-MST algorithm and further verify the effectiveness of granular-ball in suppressing noise interference, we artificially injected noisy samples into three datasets (CC, CG, SF) at different proportions ranging from 0 to 20\%, denoted as rate. By running the algorithm under these varying noise levels and comparing the resulting clustering performance in terms of NMI and ARI, we analyze its stability and resilience to noise contamination.

\begin{figure}[!htbp]
  \centering
  \captionsetup[subfigure]{font={small,bf}, labelfont=bf, skip=2pt}
  \begin{subfigure}[t]{\columnwidth}
    \centering
    \includegraphics[trim=0 2bp 0 0,clip,width=\linewidth]{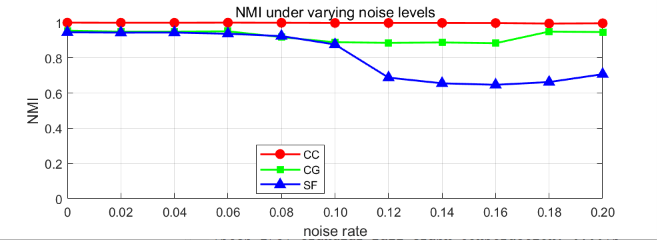}
    \caption{NMI}\label{fig:robustness-nmi}
  \end{subfigure}\par\medskip
  \begin{subfigure}[t]{\columnwidth}
    \centering
    \includegraphics[width=\linewidth]{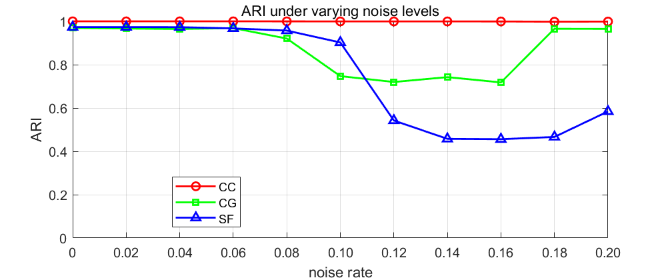}
    \caption{ARI}\label{fig:robustness-ari}
  \end{subfigure}
  \caption{Robustness of LDP-GB-MST to noise on CC, CG, and SF at noise rates ranging from 0\% to 20\%. (a) NMI. (b) ARI.}
  \label{fig:robustness}
\end{figure}

As shown in the figure, the LDP-GB-MST algorithm maintains excellent clustering performance on the simple-structured CC dataset across all noise ratios. The NMI and ARI values of CC remain nearly unchanged as noise proportion increases up to 20\%, which demonstrates strong anti-noise capability on datasets with simple cluster structures. In contrast, for the relatively complex CG and SF datasets, the clustering metrics stay stable at low noise levels. Once the noise ratio exceeds 10\%, both NMI and ARI drop remarkably, especially for the SF dataset, indicating that high-level noise severely degrades the clustering quality for datasets with intricate structures. The results reveal that the algorithm is robust to noise for simple datasets, while its performance on complex datasets is sensitive to heavy noise contamination. For such complex datasets, future work can explore preprocessing strategies to remove noise samples before conducting clustering with the proposed algorithm.

\subsection{Statistical Significance Analysis}
\label{subsec:significance}

On the 23 datasets with fewer than $10^8$ samples, we applied the Friedman test~\cite{demsar2006} and the Iman--Davenport test~\cite{iman1980} to the NMI and ARI results; the outcomes are given in Table~\ref{tab:friedman}. Missing entries (``---'') share the average rank of the remaining positions within the same dataset, preserving the Friedman rank-sum identity. The $p$-values under both metrics are far below $0.05$, rejecting the null hypothesis that the $13$ methods perform equally and confirming significant differences among them.

\begin{table}[!htbp]
\renewcommand{\arraystretch}{1.0}
\caption{Average ranks of each method on NMI and ARI over 23 datasets. Smaller is better; \textbf{bold} indicates the best rank per column. Missing results (`---') share the pooled average of the leftover ranks per row so that the Friedman rank-sum identity is preserved.}
\label{tab:avg_ranks}
\centering\scriptsize
\setlength{\tabcolsep}{4pt}
\begin{tabular}{lccc}
\toprule
Method & NMI rank & ARI rank & Avg. rank \\
\midrule
\textbf{LDP-GB-MST} & \textbf{3.33} & \textbf{2.46} & \textbf{2.89} \\
GBUSC & 3.50 & 3.57 & 3.53 \\
FAST-LDP-MST & 3.76 & 3.61 & 3.68 \\
FSC-PLGB & 3.85 & 4.02 & 3.93 \\
USPEC & 4.24 & 4.30 & 4.27 \\
GBDP & 7.43 & 7.63 & 7.53 \\
KS-FDPC & 7.98 & 8.43 & 8.21 \\
FDBC & 8.74 & 9.15 & 8.95 \\
BlockDPC & 9.02 & 9.02 & 9.02 \\
FSSC & 9.11 & 9.02 & 9.07 \\
GBK-DPC & 9.26 & 9.09 & 9.17 \\
GBSC & 10.30 & 10.17 & 10.24 \\
FDPAN & 10.48 & 10.52 & 10.50 \\
\bottomrule
\end{tabular}
\end{table}
\begin{table}[!htbp]
\renewcommand{\arraystretch}{1.05}
\caption{Friedman $\chi^2$ and Iman--Davenport $F$ tests for statistical significance across 23 datasets.}
\label{tab:friedman}
\centering\scriptsize
\setlength{\tabcolsep}{6pt}
\begin{tabular}{lcccc}
\toprule
\multirow{2}{*}{Metric} & \multicolumn{2}{c}{Friedman $\chi^2$ Test} & \multicolumn{2}{c}{Iman--Davenport $F$ Test} \\
\cmidrule(lr){2-3}\cmidrule(lr){4-5}
 & $\chi^2$ (df=12) & $p$-value & $F$(12, 264) & $p$-value \\
\midrule
NMI & 143.507 & $<\!10^{-20}$ & 23.829 & $<\!10^{-20}$ \\
ARI & 154.944 & $<\!10^{-20}$ & 28.158 & $<\!10^{-20}$ \\
\bottomrule
\end{tabular}
\end{table}

\begin{figure}[!htbp]
  \centering
  \captionsetup[subfigure]{font={small,bf}, labelfont=bf, skip=2pt}
  \begin{subfigure}[t]{0.49\columnwidth}\centering
    \includegraphics[width=\linewidth]{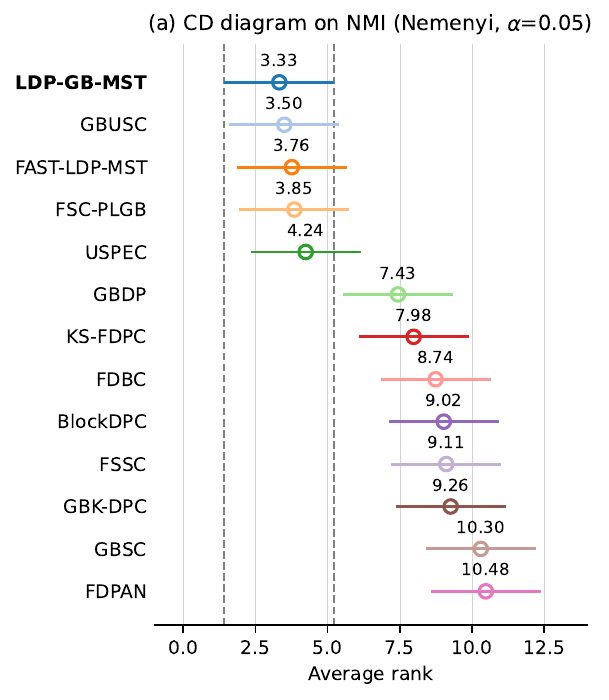}
  \end{subfigure}\hfill
  \begin{subfigure}[t]{0.49\columnwidth}\centering
    \includegraphics[width=\linewidth]{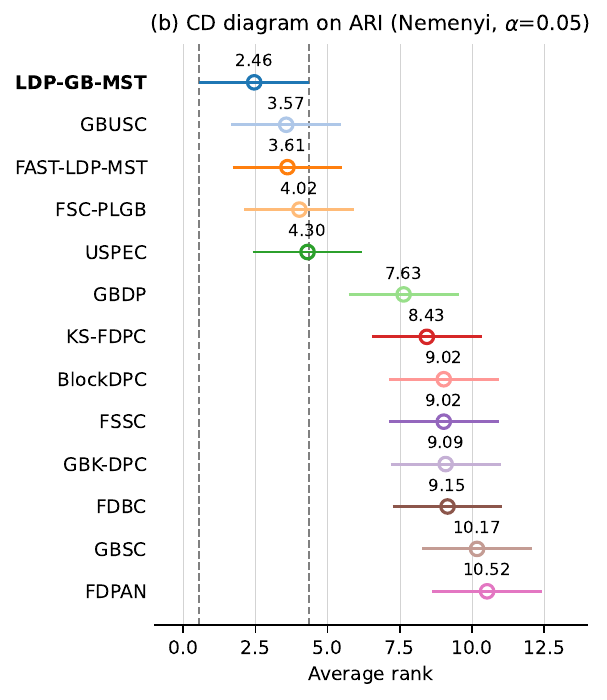}
  \end{subfigure}
  \caption{Critical difference (CD) diagrams from the Nemenyi post-hoc test on NMI and ARI ($\alpha=0.05$, $k=13$, $N=23$, $\mathrm{CD}=3.805$). Each row corresponds to one method, the horizontal axis is the average rank (lower is better), and the error bar is centered at the average rank with total length $\mathrm{CD}$. The two dashed lines mark the boundaries of the best method's error bar; a method whose error bar does not intersect this interval has an average rank differing from the best by more than CD, and is significantly worse than the best at $\alpha=0.05$.}
  \label{fig:cd-diagram}
\end{figure}

Table~\ref{tab:avg_ranks} lists the average ranks. LDP-GB-MST ranks first on both metrics, with average ranks of $3.33$ on NMI and $2.46$ on ARI, while GBUSC comes second with $3.50$ and $3.57$. The critical difference diagram from the Nemenyi post-hoc test~\cite{demsar2006} is shown in Fig.~\ref{fig:cd-diagram}, with $\mathrm{CD}=3.805$. The rank gaps from LDP-GB-MST to GBUSC, FAST-LDP-MST, FSC-PLGB, and USPEC are all within CD, so no significant difference is detected between LDP-GB-MST and any of these four methods at $\alpha=0.05$. The gaps to the remaining $8$ methods exceed CD, so LDP-GB-MST is statistically better than each of them at $\alpha=0.05$.

\section{Conclusion}
\label{sec:conclusion}

We propose LDP-GB-MST, a granular ball-based minimum spanning forest algorithm for large-scale data clustering. It first extracts local density representatives and then groups them into granular balls, reducing the scale of data from $N$ samples to $M$ balls. We build a sparse granular ball graph whose edge weights combine relative geometric distance with shared neighborhood density. We then run minimum spanning forest partitioning under a minimum-cluster-size constraint and propagate the ball labels back to the raw samples.

Experiments on 25 datasets show that LDP-GB-MST covers clustering scenarios ranging from small datasets to datasets with 100 million samples. Under full-sample input, the running time and clustering accuracy on datasets with approximately $10^6$--$10^7$ samples are competitive, whereas some comparison methods failed to complete or produce valid outputs on these datasets. The results on the real datasets and the Salinas hyperspectral data further show that the shared-neighborhood granular ball graph with MSF partitioning yields relatively stable clustering results across a range of data structures. On CC\_100M and CG\_100M, LDP-GB-MST achieves the highest NMI and ARI with average running times of 631.9~s and 628.1~s, respectively.

The method still has limitations on some high-dimensional real data. On JAFFE, Palm, and USPS, LDP-GB-MST did not achieve the best result, suggesting that uniform Principal Component Analysis (PCA) pre-processing combined with the current granular ball construction does not yet fully preserve the class-discriminative structure in some high-dimensional data. A follow-up direction is to combine LDP-GB-MST with similarity measures, feature representations, and granular ball construction strategies tailored for high-dimensional data, in order to further improve applicability on high-dimensional sparse data. Granular ball generation and graph construction are currently offline; extending them to dynamic data settings via local updates and parameter self-adaptation, together with coupling LDP-GB-MST with consensus-oriented approaches such as clustering ensembles~\cite{wei2025self}, are natural next steps.

\section*{Acknowledgment}
This work was supported in part by the Project of National Natural Science Foundation of China under Grant 62221005, Grant 62376045, Grant 62222601, Grant 62176033, and Grant 62450043, in part by the Natural Science Foundation of Chongqing (China) under Grant CSTB2025NSCQ-GPX0420, Grant CSTB2022NSCQ-MSX0258, Grant CSTB2022TIAD-KPX0196, and Grant CSTB2023NSCQMSX0036, in part by the Project of Chongqing Municipal Education Commission, China under Grant KJZD-K202301402, Grant KJQN202201413, Grant HZ2021008, Grant HZ2021014, and Grant KJZD-M202201401, in part by the General Project of Ministry of Education Foundation on Humanities and Social Sciences under Grant 25YJAZH243, and in part by the Project of Chongqing Municipal Higher Education Teaching Reform Research under Grant 252152.

\bibliographystyle{IEEEtran}
\bibliography{references}

\end{document}